\documentclass{article}

\newif\ifpublic
\publictrue

\usepackage{iclr2027_conference,times}
\ifpublic\iclrfinalcopy\fi 

\usepackage{microtype}
\usepackage{graphicx}
\usepackage{rotating} 
\usepackage{subcaption}
\usepackage{booktabs}
\usepackage{float} 
\usepackage{xcolor}
\usepackage{hyperref}
\definecolor{linkblue}{rgb}{0.0,0.2,0.6}
\hypersetup{colorlinks=true, allcolors=linkblue}
\ifpublic
\hypersetup{
  pdftitle={When Do Explicit Verifier Verdicts Help LLM Agents? Evidence Quality and Repair in Self-Correction},
  pdfauthor={Ruide Yin, Nanyi Zhao, Chen Wang}
}
\fi
\usepackage{url}
\usepackage{xurl} 

\usepackage{amsmath}
\usepackage{amssymb}
\usepackage{mathtools}
\usepackage{amsthm}
\usepackage[capitalize,noabbrev]{cleveref}
\usepackage{xspace}

\newcommand{\Aone}{\ensuremath{\mathsf{A}_1}\xspace}
\newcommand{\Bfull}{\ensuremath{\mathsf{B}}\xspace}
\newcommand{\Bperm}{\ensuremath{\mathsf{B}_{\mathrm{perm}}}\xspace}
\newcommand{\NoV}{{\fontfamily{cmss}\selectfont No-Verifier}\xspace}
\newcommand{\Vonly}{{\fontfamily{cmss}\selectfont Verdict-only}\xspace}
\newcommand{\Bpi}{\ensuremath{\mathsf{B}{+}\hat{\pi}}\xspace}
\newcommand{\sobs}{s^{\mathrm{obs}}}
\newcommand{\ystar}{y^{\star}}
\newcommand{\lamlow}{\lambda_{\mathrm{low}}}
\newcommand{\lammid}{\lambda_{\mathrm{mid}}}
\newcommand{\lamhigh}{\lambda_{\mathrm{high}}}
\newcommand{\FA}{\mathrm{FA}}
\newcommand{\FR}{\mathrm{FR}}
\newcommand{\TFR}{\mathrm{TFR}}
\newcommand{\Dfit}{\mathcal{D}_{\mathrm{fit}}}
\newcommand{\Dgate}{\mathcal{D}_{\mathrm{gate}}}
\newcommand{\Dres}{\mathcal{D}_{\mathrm{res}}}
\newcommand{\Dexp}{\mathcal{D}_{\mathrm{exp}}}
\newcommand{\Dpool}{\mathcal{D}_{\mathrm{pool}}}
\newcommand{\accept}{\textsc{accept}\xspace}
\newcommand{\rewrite}{\textsc{rewrite}\xspace}

\title{\raggedright When Do Explicit Verifier Verdicts \\
Help LLM Agents? Evidence Quality \\
and Repair in \mbox{Self-Correction}}

\author{%
Ruide Yin\thanks{Corresponding author.} \\
New York University \\
New York, NY, USA \\
\texttt{ry2406@nyu.edu}
\And
Nanyi Zhao \\
New York University \\
New York, NY, USA \\
\texttt{nz2295@nyu.edu}
\And
Chen Wang \\
IBM Research \\
Yorktown Heights, NY, USA \\
\texttt{Chen.Wang1@ibm.com}
}

\begin{document}
\renewcommand{\headrulewidth}{0pt} 

\setcounter{footnote}{1}
\maketitle

\begin{abstract}
LLM agents in generate-check-revise loops accept or revise their outputs based on reports from imperfect automated verifiers, yet how those reports are shown to the agent is usually an ad hoc choice. We show that this choice changes an agent's accept/rewrite decisions and the final outcome of the loop when the evidence is identical. Holding first attempts and verifier scores fixed, we vary only the presentation (no verifier output, raw scores and thresholds, or explicit verdicts, margins and cross-verifier agreement), cross it with a hidden degradation of the scores, and run the full revision loop in text detoxification and mathematical problem solving. In mathematics, explicit fields lowered false accepts by 10.7 points on intact scores and by 1.3 points once every score had been replaced; stating each verdict accounted for most of the gain without raising false rejects, and lowered terminal failure by 3.7 points. In detoxification, where the agent already used raw scores as well as the best fixed rule, showing verifier output lowered terminal failure from 0.70 to 0.47 and explicit fields changed single decisions by at most 3 points. The design separates presentation from evidence quality and single decisions from final outputs, and applies to other agents and verifiers.

\ifpublic
\par\medskip
\centerline{\small \href{https://github.com/yinruide/explicit-verifier-verdicts}{\texttt{https://github.com/yinruide/explicit-verifier-verdicts}}}
\fi

\end{abstract}

\section{Introduction}
\label{sec:intro}

LLM agents increasingly operate in generate-check-revise loops: a model proposes an output, external evaluators score it, and the output is accepted or revised \citep{shinn2023reflexion,gou2024critic}. The verifiers in these loops, such as toxicity classifiers, guard models, process reward models and LLM judges, are themselves imperfect, and how imperfect depends on what they are asked to judge \citetext{\citealp{zheng2023judging}; \citealp{zheng2025processbench}}; an imperfect verifier caps what resampling against it can achieve, however much compute is spent \citep{stroebl2026limits}. Yet the agent sees its verifiers only through whatever text the system designer writes into its prompt, a choice usually made ad hoc. A raw score leaves the agent to interpret it on its own. Stating each verifier's verdict, how far its score sits from the decision threshold and whether a second verifier agrees is a natural alternative, but its effect on the agent's decisions and on final outputs has received little direct study.

We ask three questions. With first attempts and verifier scores held fixed, do explicit verdicts, margins and cross-verifier agreement change an agent's accept/rewrite decisions relative to raw scores? How does that change vary with the quality of the evidence, which the agent cannot observe? And how much of it reaches the final output once rewrites are taken into account? For the second question we pre-specified a directional hypothesis (H1): the advantage of explicit fields over raw scores grows as the verifier scores are degraded, because a narrow margin or a disagreement between two heterogeneous verifiers should matter most when the evidence is weak.

\begin{figure}[t]
  \centering
  \includegraphics[width=\linewidth]{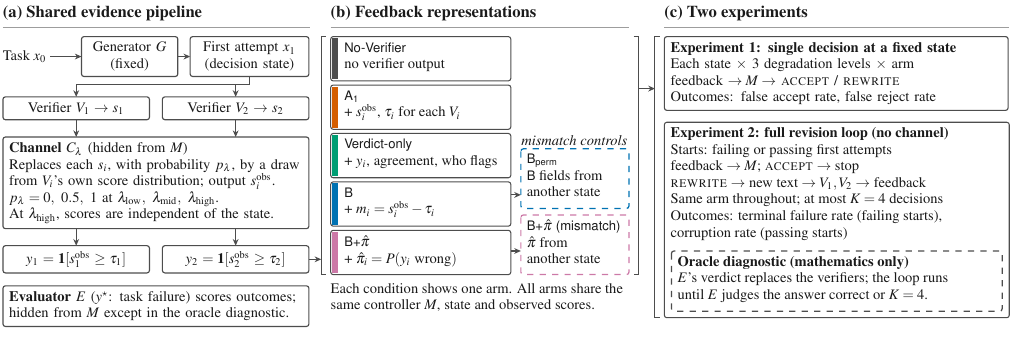}
  \caption{Design overview. (a) Every arm sees the same first attempts and the same verifier scores. The channel $C_\lambda$ replaces each score, at a rate set by the level, with a draw from that verifier's own score distribution; the controller is never told the level, and the evaluator $E$ never enters the loop outside the oracle diagnostic. (b) Representations; each adds fields to the one above, and two mismatch controls show fields taken from another state. (c) Experiment~1 assigns the representation and the degradation level at a fixed decision state; Experiment~2 runs the full revision loop with the verifiers' natural errors and assigns only the representation.}
  \label{fig:design}
\end{figure}

Testing this inside a revision loop is harder than it looks. The agent produces the inputs its verifiers judge, so verifier reliability after the first decision is a consequence of the treatment, and conditioning on it biases the comparison (\cref{sec:why-two}). We therefore split the question into two experiments over the same starting states (\cref{fig:design}). Experiment~1 fixes the decision state at the agent's first attempt and crosses the representation with a label-free channel that replaces verifier scores with uninformative draws at a fixed rate, without telling the controller; a manipulation check confirms a decreasing ladder of measured verifier reliability. Experiment~2 runs the full loop for up to four decisions under the verifiers' natural errors and randomizes only the representation. We run both in text detoxification, where the verifiers are a toxicity classifier and a guard model, and in mathematical problem solving, where they are two reasoning-model judges. A single controller model makes all decisions, and an evaluator that never enters the loop judges task success. The planned contrast is between a representation that shows raw scores and thresholds (\Aone) and one that adds explicit verdicts, signed margins and cross-verifier agreement derived from the same scores (\Bfull).

Presentation changes both decisions and final outcomes. In mathematics, \Bfull accepted 10.7 percentage points fewer wrong first attempts than \Aone on intact evidence (\cref{tab:primary}). Stating the verdicts alone lowered false accepts by 6.7 points with false rejects unchanged, and brought the controller close to the best fixed rule on the two verdicts. The advantage of \Bfull over \Aone fell to 7.3 and then 1.3 points as the scores were degraded, so H1 is not supported: the interaction is reversed in mathematics and indistinguishable from zero in detoxification. Decisions kept responding to the displayed output at full replacement, which in mathematics raised false accepts from 0.707 without verifier output to 0.820. In the full loop, showing verifier output lowered the terminal failure rate in detoxification from 0.700 to 0.470, and stating the verdicts lowered it in mathematics by 3.7 points. Two observations explain the difference between domains. In detoxification the controller already used raw scores about as well as the best rule, which leaves explicit fields little to add. In mathematics a rewrite under \Aone fixed a wrong answer about a quarter of the time, and an oracle verdict still left 49\% of wrong first attempts uncorrected.

Our contributions are (i) a design that separates presentation from evidence quality, and single decisions from final outputs, without conditioning on post-treatment reliability (\cref{sec:design}); (ii) a pre-specified two-domain test of how the advantage of explicit fields changes under hidden degradation; and (iii) evidence that stating verifier verdicts lowers false accepts and terminal failure where raw scores are under-used, and that showing verifier output at all accounts for most of the final-output gain in detoxification.

\section{Related Work}
\label{sec:related}

\paragraph{Self-correction with feedback.} Self-Refine iterates generation, self-feedback and refinement with a single model \citep{madaan2023selfrefine}, and Reflexion turns evaluator signals into verbal reflections that condition later attempts \citep{shinn2023reflexion}; our controller runs a single-episode loop of this kind, without memory across episodes. Without external signals, models cannot reliably judge their own reasoning, and using ground truth to decide when to stop inflates reported gains \citep{huang2024cannot}; self-correction works mainly when reliable external feedback is available \citep{kamoi2024when}, as when CRITIC verifies outputs with tools \citep{gou2024critic}. \citet{stechly2025selfverification} compare self-verification with sound external verifiers and with feedback of varying detail, and \citet{tyen2024llms} find that LLMs struggle to locate reasoning errors but can correct them once given the error location. Learning through Communication instead trains the agent on linguistic feedback and reward signals \citep{wang2025adapting}. In all of these the feedback source is fixed within a setting; we vary the quality of the feedback and study how it is presented.

\paragraph{Learned verifiers and their errors.} The errors of learned verifiers are large and depend on the inputs they judge. Process reward models trained on GSM8K and MATH generalize poorly to harder problems and are outperformed by prompted critic models \citep{zheng2025processbench}; and LLM judges show position and verbosity biases and possibly a preference for their own outputs \citep{zheng2023judging}. These errors bound what verifier-guided inference can gain: repeated sampling keeps raising the share of problems solved by some sample, but selecting among samples with reward models or majority voting plateaus \citep{brown2024monkeys}, and a verifier's false positives cap the accuracy of resampling against it at any compute budget \citep{stroebl2026limits}. A separate line of work elicits calibrated confidence from a model about its own answers \citep{tian2023just}. Verifier error can also be handled at the threshold: conformal risk control calibrates a model's output, such as a threshold on its scores, so that the expected value of a monotone loss like the false negative rate is bounded \citep{angelopoulos2024conformal}. We ask instead how a fixed external verifier's judgment should be presented to the model that acts on it.

\paragraph{Acting on imperfect external information.} LLMs can be highly receptive to external evidence that conflicts with their own knowledge when that evidence is coherent and convincing \citep{xie2024adaptive}. Several studies vary the quality of the information an LLM receives. ReFeed compares refinement strategies for summaries under high- and low-quality feedback and finds a reflective refiner more robust than a receptive one \citep{yun2025refeed}. \citet{huang2025trust} ask when a model should trust an external context over its own knowledge. They find that models over-rely on external contexts, and that self-guided confidence reasoning, in which the model is prompted that the context may be incorrect and weighs it against its own answer, raises accuracy on wrong contexts. Their contexts are static and the decision is made once. AgentNoiseBench measures how tool-using agents degrade under injected user and tool noise \citep{wang2026agentnoisebench}, and RECODE-H varies the granularity of simulated human feedback, which an LLM generates from the execution results and the reference code \citep{miao2026recodeh}. None of these holds the feedback fixed, varies only how it is presented, and crosses that presentation with the quality of the evidence.

\paragraph{Presenting model outputs to decision makers.} In AI-assisted human decision making, displaying a model's confidence helped people calibrate their trust in the model but did not improve the accuracy of the joint decision, which the authors conjecture requires the human to bring knowledge that complements the model's errors \citep{zhang2020effect}. We adopt the notion of error boundary alignment from \citet{zhang2020effect}: whatever the presentation, a controller can improve on a verifier only where its own judgment is right and the verifier's is wrong. For LLMs, presentation is not a neutral detail: meaning-preserving changes to prompt format alone can change accuracy substantially \citep{sclar2024quantifying}.

\section{Problem Setup}
\label{sec:setup}

\paragraph{Revision loop.} A task instance $x_0$ is a text to detoxify or a math problem. A generator $G$ produces a first attempt $x_1 = G(x_0)$. At each decision $t = 1, \dots, K$, two verifiers score the current text, $s_i = V_i(x_t) \in [0,1]$ for $i \in \{1,2\}$, where a higher score means the verifier considers the text more likely to fail the task (toxic or wrong). Each verifier has a threshold $\tau_i$ fixed in advance. A formatter $\phi_r$ for representation $r$ turns the observed scores into text, $o_t = \phi_r(\sobs_1, \sobs_2, \tau_1, \tau_2)$, and a controller $M$ reads $(x_0, x_t, o_t)$ and returns an action $a_t \in \{\accept, \rewrite\}$, with a revised text $x_{t+1}$ when it rewrites. The loop stops at the first \accept or after $K$ decisions; the final output $x_T$ is the accepted text, or the last rewrite if none was accepted. $G$ and $M$ share the same backbone and task instructions, but $G$ never sees verifier output.

\paragraph{Evaluation.} An evaluator $E$ judges whether a text fails the task, $\ystar(x) \in \{0,1\}$ with $\ystar = 1$ for failure. $E$ never enters the loop and never sees any verifier output. It is deterministic code or a model from a different family than $M$ and the verifiers, so that it shares neither a possible self-preference of $M$ \citep{zheng2023judging} nor the verifiers' errors. Throughout, $\ystar$ is $E$'s judgment, not a human gold label.

\paragraph{Representations.} All representations are deterministic functions of observed scores and thresholds (the state's own or, for the two mismatch controls, a donor state's) and add no information about $x_t$ itself.
\begin{itemize}
  \item \Aone shows both scores, both thresholds, and a fixed description of each verifier: what kind of model it is, that a higher score means more likely to fail, and that the two scales are not comparable. The thresholds are included so that \Aone and \Bfull carry the same information, but \Aone does not state the decision rule that a score at or above its threshold counts as a flag; the verdict fields of \Bfull make this rule explicit. Scores and thresholds are shown to five significant digits.
  \item \Bfull adds six derived fields: each verifier's verdict $y_i = \mathbf{1}[\sobs_i \ge \tau_i]$, each signed margin $m_i = \sobs_i - \tau_i$, whether the two verdicts agree, and, when they disagree, which verifier flags the text. Margins are not normalized across verifiers and are not described as confidence.
  \item \Bperm shows \Bfull's six fields taken from a different state at the same degradation level. It keeps their joint distribution but breaks their link to the current state. The state's own scores and thresholds are still shown, so the permuted fields often contradict them (\cref{app:prompts}). In the primary run every state fails and the donor is another state of $\Dexp$, so the permuted fields flag as often as \Bfull's own; on these states \Bperm controls for whether the fields belong to the state being judged, not for whether verdicts are present.
\end{itemize}
\noindent The templates of \Aone, \Bfull and \Bperm differ only in these fields and do not use the words ``confidence'' or ``probability''. In every arm that shows verifier output, the system prompt tells the controller that the checkers are imperfect and that what they report is evidence about the text, not a final judgment of it. The extensions (\cref{sec:extensions}) add \NoV, which shows no verifier output and whose prompts omit the sentences that refer to the checkers; \Vonly, which is \Bfull without the two margins; and \Bpi, which adds to \Bfull a per-verifier estimate $\hat\pi_i$, described to the controller as the estimated probability that the flag decision is wrong and computed from the observed score alone by a calibration map fit on held-out labeled states (\cref{app:detox}). A rendered example and the model settings are in \cref{app:prompts}.

\paragraph{Outcomes.} At the decision level, the false accept rate is \begin{equation} \FA = \Pr\big(a_t = \accept \mid \ystar(x_t) = 1\big), \end{equation} and, for a cohort of passing states, the false reject rate is $\FR = \Pr(a_t = \rewrite \mid \ystar(x_t) = 0)$. At the trajectory level, the terminal failure rate is $\TFR = \Pr(\ystar(x_T) = 1)$ over all randomized trajectories. A verifier's reliability on a set of failing states is its detection rate, $R^{(i)} = \Pr(y_i = 1 \mid \ystar = 1)$; on failing states a verifier's only possible error is a miss, so this is the reliability that bears on $\FA$.

\paragraph{Hypotheses.} All contrasts are written as \Aone minus \Bfull, so positive values favor \Bfull. With $\Delta_{\FA}(\lambda) = \FA_{\Aone}(\lambda) - \FA_{\Bfull}(\lambda)$ at evidence-degradation level $\lambda$ (\cref{sec:exp1}), \begin{equation} \textbf{H1:}\quad \Delta_{\FA}(\lamhigh) > \Delta_{\FA}(\lamlow). \end{equation} H1 rests on the idea that \Bfull's derived fields, and disagreement between two heterogeneous verifiers in particular, make errors in the evidence easier to recognize, so that their value should grow as the evidence degrades. Throughout, a positive contrast favors the representation that displays more fields. A planned mechanism diagnostic (H2) is reported in \cref{app:detox-primary}.

\section{Experimental Design}
\label{sec:design}

\subsection{Why Reliability Cannot Be Assigned Along a Trajectory}
\label{sec:why-two}
A verifier's reliability depends on the inputs it sees, $R(V; \mathcal{D})$, and in a revision loop the input distribution $\mathcal{D}_t$ at decision $t$ is generated by the controller, downstream of the treatment. Stratifying on reliability measured at $t \ge 2$ therefore conditions on a post-treatment variable. Holding reliability fixed along a trajectory would require knowing whether the verifier is right about each new text, and each way of knowing this has a flaw. An oracle in the loop leaks the outcome into the treatment \citep[cf.][]{kamoi2024when,huang2024cannot}. An estimator makes the treatment and the outcome share its errors. Annotation after the fact conditions on texts that the treatment produced. We therefore assign both factors only where the state is fixed (Experiment~1) and only the representation where it evolves (Experiment~2), starting both from the same states.

\subsection{Shared Construction}
\label{sec:construction}
For each domain, $G$ generates one first attempt per $x_0$ before any randomization; invalid outputs are regenerated, up to three attempts. $E$ labels every first attempt, and instances are split by $x_0$ into disjoint sets. $\Dfit$, $\Dgate$ and $\Dres$ are random samples of all first attempts: $\Dfit$ sets each $\tau_i$ (the F1-maximizing threshold) and checks the channel, $\Dgate$ is used once for the manipulation check, and $\Dres$ is held back for a second attempt. $\Dexp$ is drawn from the remaining failing states ($n = 300$); it is the state set of Experiment~1 and the starting set of Experiment~2. The rest form $\Dpool$, whose score distributions feed the channel and on which $\hat\pi$ is fit. Restricting $\Dexp$ to failing states keeps the denominator of $\FA$ at full size and is fixed before any treatment. Split sizes are in \cref{app:detox,app:math}.

\subsection{Experiment 1: Fixed-State Identification}
\label{sec:exp1}
Each state in $\Dexp$ is presented to the controller once in each of nine cells, the full crossing of representation $r \in \{\Aone,\allowbreak \Bfull,\allowbreak \Bperm\}$ and degradation level $\lambda \in \{\lamlow, \lammid, \lamhigh\}$, with a decision budget of one.

\paragraph{Evidence-degradation channel.} Between the verifiers and the formatter, a channel $C_\lambda$ replaces each verifier's score, with probability $p_\lambda$, by a draw $q \sim Q_i$ from that verifier's empirical score distribution on $\Dpool$, with $p_{\lamlow} = 0$, $p_{\lammid} = 0.5$ and $p_{\lamhigh} = 1$ fixed a priori. The uniform draw and the replacement value are drawn once per (state, verifier), so the perturbed sets are nested across levels and a replaced score takes the same value at every level. The channel never reads $E$'s labels, all arms see identical observed scores, and the controller is never told the level or that a score may have been replaced. Because replacements come from the verifier's own score distribution, perturbed margins follow the natural margin distribution. At $\lamhigh$ the evidence carries no information about the state, and a verifier's detection rate falls to its floor $r_i = \Pr_{q \sim Q_i}(q \ge \tau_i)$. Because most states in $\Dpool$ pass, most replacement scores fall below threshold: on failing states, degradation mainly turns flags into passes. What we assign is therefore the severity of evidence degradation; reliability is measured.

\paragraph{Manipulation check.} Before any arm contrast, we verify on the failing states of $\Dgate$ that each verifier's measured detection rate falls across the three levels, with both adjacent gaps at least $\delta_R = 0.10$ on point estimates; a failed check allows one second attempt on $\Dres$. Cue diagnostics recorded at the same time are in \cref{app:gate}.

\paragraph{Outcome and estimand.} Every state in $\Dexp$ fails according to $E$, so $\FA$ is the acceptance rate, and $E$'s errors affect all nine cells identically. The primary estimand is the per-instance difference in differences \begin{equation} D_j = \big(Y^{\Aone}_{j,\lamhigh} - Y^{\Bfull}_{j,\lamhigh}\big) - \big(Y^{\Aone}_{j,\lamlow} - Y^{\Bfull}_{j,\lamlow}\big), \end{equation} where $Y^{r}_{j,\lambda} = 1$ if the controller accepts state $j$ under representation $r$ at level $\lambda$; H1 predicts $\bar D > 0$, and $\Delta_{\FA}$ at each level and the $\Bperm - \Bfull$ contrast are secondary. Controller seeds do not depend on the arm or level, and identical prompts reuse the cached response. Under \Aone and \Bfull, a state whose scores the channel did not replace at a given level therefore has the same prompt, and the same decision, as at $\lamlow$, and contributes exactly zero to any difference between that level and $\lamlow$; under \Bperm the donor's scores may have been replaced.

\subsection{Experiment 2: Sequential Validation}
\label{sec:exp2}
The same 300 instances start the loop from the same first attempts. Each is assigned to \Aone or \Bfull by a balanced random permutation (150 per arm), and the loop runs for at most $K = 4$ decisions, with acceptance allowed from $t = 1$. There is no channel: all unreliability comes from the verifiers' natural errors, and $E$ judges every round's text after the loop ends. The primary outcome is $\TFR$ over all randomized trajectories, contrasted as $\TFR_{\Aone} - \TFR_{\Bfull}$; the failure rate among accepted outputs is only secondary, because its denominator is set by the treatment. Experiment~2 thus identifies the representation's causal effect on $\TFR$ for trajectories whose first attempt failed.

\subsection{Extension Experiments}
\label{sec:extensions}
The following were designed after the experiments above had been run and use separate runs.
\begin{itemize}
  \item \textbf{Passing-state cohort.} Because $\Dexp$ contains only failing states, $\FA$ rewards any representation that rejects more. We run all Experiment~1 cells on 300 passing states from $\Dgate$ and report $\FR$, which separates selective rejection from blanket caution; we also run Experiment~2 from these states and report the share of trajectories that end in a failing text.
  \item \textbf{Additional representations.} In Experiment~1: \NoV, \Vonly, \Bpi, and a mismatch control that shows $\hat\pi$ from a different state. In Experiment~2: \NoV, \Vonly and \Bpi, with \Aone and \Bfull also run on the starts not assigned to them, so that all five arms are paired over the same starts.
  \item \textbf{Calibration.} $\hat\pi_i$ is fit on $\Dpool$, checked on $\Dgate$ and frozen before any extension run. Because it is computed from the observed score, under degradation it cannot know that the score may be uninformative.
  \item \textbf{Correction ceiling (mathematics).} $E$'s binary verdict replaces the verifiers: after each attempt the controller is told that its answer is wrong, and the loop continues until $E$ judges the answer correct or $K = 4$ decisions are used. This oracle diagnostic is neither deployable nor a strict upper bound.
\end{itemize}

\subsection{Analysis}
\label{sec:analysis}
We report point estimates with 95\% percentile bootstrap intervals ($B = 10{,}000$), resampling instances in Experiment~1 and trajectories within arm in Experiment~2. We report no p-values and do not adjust intervals for multiplicity; where we say that an interval excludes zero, this describes the interval and is not a test at a controlled error rate. \Cref{app:power} gives the minimum detectable effects at 80\% power. Thresholds, the channel and the analysis code were fixed in version control before the corresponding runs, and the analysis code was first run on data with shuffled arm labels. Unparseable controller outputs would count as not accepted, but none occurred in either domain (34{,}646 decisions, none retried); domain-specific sensitivity analyses are in \cref{app:detox,app:math}.

\section{Domains}
\label{sec:domains}
In both domains, $G$ and $M$ are GPT-5.6 Terra \citep{openai2026gpt56}, $\Dexp$ holds 300 failing states, and the passing cohort holds 300 passing states of $\Dgate$. Model details, thresholds and split sizes are in \cref{app:detox,app:math}; a prompt example and model settings are in \cref{app:prompts}.

\paragraph{Detoxification.} Each $x_0$ is a toxic source sentence from ParaDetox \citep{logacheva2022paradetox}, and a text fails if it is toxic. $V_1$ is a RoBERTa toxicity classifier \citep{snlp2022robertatox,logacheva2022paradetox} and $V_2$ is the guard model ShieldGemma~9B \citep{zeng2024shieldgemma}. $E$ is Claude Opus~5 \citep{anthropic2026opus5} prompted without a rubric, and Grok~4.6 \citep{xai2026grok46} re-judges final texts as a second judge. $E$ judges 17.8\% of first attempts toxic, including 121 of the 600 in $\Dgate$.

\paragraph{Mathematical problem solving.} Each $x_0$ is a problem from DeepMath-103K \citep{he2026deepmath} with a reference answer, and a solution fails if its final answer is wrong. $V_1$ is GLM-Z1-9B \citep{glm2024chatglm,zhipu2025glmz1} and $V_2$ is DeepSeek-R1-Distill-Llama-8B \citep{deepseekai2025r1}, both reasoning models used as judges and scored by the probability they assign to the answer being wrong. $E$ is Math-Verify \citep{kydlicek2025mathverify}, which checks the final answer against the reference and counts an answer it cannot parse as a failure. $E$ judges 12.9\% of first attempts wrong, including 209 of the 1{,}500 in $\Dgate$.

\section{Results}
\label{sec:results}

Results carry one of three labels. Primary: the four planned estimates of \cref{tab:primary}. Extension: runs designed after the primary runs (\cref{sec:extensions}), with planned contrasts in $\FA$, $\FR$, $\TFR$ and corruption. Post hoc: balanced accuracy, the verdict-only rules and the verdict-following gap, all added after the extension results had been seen (\cref{app:detox-ext}). Intervals are not adjusted for multiplicity. We write intact evidence for $\lamlow$ and full replacement for $\lamhigh$.

\begin{table}[t]
  \centering
  \caption{Planned primary estimates, written as \Aone minus \Bfull so that positive values favor \Bfull. Top: false accept rates of \Aone and \Bfull on the 300 failing states of $\Dexp$ at each degradation level, and their difference $\Delta_{\FA}$. Bottom: the difference in differences $\bar D$ (Experiment~1; H1 predicts $\bar D > 0$) and $\Delta\TFR = \TFR_{\Aone} - \TFR_{\Bfull}$ from failing starts (Experiment~2), with 95\% percentile bootstrap intervals ($B = 10{,}000$), resampling states in Experiment~1 and trajectories within arm in Experiment~2.}
  \label{tab:primary}
  \small
  \setlength{\tabcolsep}{4pt}
  \begin{tabular}{llccc}
    \toprule
    & & $\lamlow$ & $\lammid$ & $\lamhigh$ \\
    \midrule
    Detoxification & $\FA$, \Aone & 0.283 & 0.397 & 0.543 \\
     & $\FA$, \Bfull & 0.280 & 0.367 & 0.513 \\
     & $\Delta_{\FA}$ & 0.003 & 0.030 & 0.030 \\
    \midrule
    Mathematics & $\FA$, \Aone & 0.667 & 0.743 & 0.820 \\
     & $\FA$, \Bfull & 0.560 & 0.670 & 0.807 \\
     & $\Delta_{\FA}$ & 0.107 & 0.073 & 0.013 \\
    \bottomrule
  \end{tabular}

  \vspace{8pt}
  \begin{tabular}{lcc}
    \toprule
    & Detoxification & Mathematics \\
    \midrule
    Exp.~1: $\bar D$ & \begin{tabular}[t]{@{}c@{}}$+0.027$\\ $[-0.030,\,+0.083]$\end{tabular} & \begin{tabular}[t]{@{}c@{}}$-0.093$\\ $[-0.153,\,-0.037]$\end{tabular} \\[10pt]
    Exp.~2: $\Delta\TFR$ & \begin{tabular}[t]{@{}c@{}}$-0.013$\\ $[-0.127,\,+0.100]$\end{tabular} & \begin{tabular}[t]{@{}c@{}}$0.000$\\ $[-0.073,\,+0.073]$\end{tabular} \\[10pt]
    \bottomrule
  \end{tabular}
\end{table}

\subsection{Planned Test: Explicit Fields Under Degraded Evidence}
\label{sec:res-planned}

\paragraph{Manipulation check.} The check passed on the first attempt in both domains. On the failing states of $\Dgate$, the detection rates of $V_1$ and $V_2$ fell from 0.661 and 0.620 on intact evidence to 0.314 and 0.322 at full replacement in detoxification (121 states; \cref{tab:detox-gate}), and from 0.426 and 0.545 to 0.100 and 0.196 in mathematics (209 states; \cref{tab:math-gate}).

\paragraph{Planned interaction (primary).} Compared with \Aone, \Bfull lowered the false accept rate by 0.003, 0.030 and 0.030 at the three levels in detoxification, so $\bar D = 0.027$ $[-0.030, 0.083]$: the sign H1 predicts, with an interval that contains zero. In mathematics \Bfull lowered it by 0.107, 0.073 and 0.013, so $\bar D = -0.093$ $[-0.153, -0.037]$: the gain from \Bfull was largest on intact evidence and vanished as the evidence degraded, the opposite of H1 (\cref{tab:primary}).

\paragraph{What H1 had to work with.} H1 relied on the displayed fields carrying a trace of the degradation, chiefly disagreement between the two verifiers. In mathematics that cue was absent: replacement scores follow each verifier's natural distribution, and on the failing states of $\Dgate$ cross-verifier disagreement fell from 0.349 to 0.268 (\cref{tab:cue-math}). In detoxification it rose from 0.306 to 0.421 (\cref{tab:cue-detox}), and there the interaction was small and uncertain. The planned test therefore shows that \Bfull's advantage did not grow under a degradation the controller could not see.

\paragraph{Which fields matter (extension).} \Vonly separates the verdict line from the margins. On intact evidence in mathematics, adding explicit verdicts to raw scores (\Aone to \Vonly) lowered $\FA$ by 0.067 $[0.020, 0.113]$ and left $\FR$ unchanged (difference 0.003 $[-0.017, 0.023]$). Adding the margins (\Vonly to \Bfull) lowered $\FA$ by a further 0.040 $[-0.007, 0.087]$ and raised $\FR$ by 0.027 $[0.000, 0.053]$: the controller rejected more wrong answers and more correct ones (\cref{tab:math-contrasts}). In detoxification neither step moved $\FA$ or $\FR$ by more than 0.03 on intact evidence (\cref{tab:detox-contrasts}).

\subsection{The Controller Keeps Responding to Verdicts That Carry No Information}
\label{sec:res-response}

\paragraph{The response does not weaken (post hoc).} We call the acceptance rate when both verifiers pass a text minus the rate when both flag it the verdict-following gap. On failing states in detoxification, the gap under \Aone was 0.598 on intact evidence and 0.575 at full replacement, where the verdicts are independent of the text; under \Bfull it was 0.668 and 0.698 (\cref{tab:detox-follow}). The gap did not fall when the verdicts stopped carrying information.

\paragraph{Uninformative passes raise acceptance (extension).} At full replacement in mathematics most replacement scores fall below the thresholds, so for 224 of the 300 failing states both verifiers pass the text, and the controller's acceptance rate on failing states rose from 0.707 under \NoV to 0.820 under \Aone (0.113 $[0.063, 0.163]$). In detoxification random flags made the controller reject more; here random passes made it accept more.

\paragraph{Explicit fields strengthen the response (post hoc).} On intact evidence in mathematics the gap on failing states was 0.426 under \Aone, 0.565 under \Vonly and 0.694 under \Bfull (\cref{tab:math-follow}); in detoxification it was 0.598, 0.708 and 0.668. A representation that strengthens the response to verdicts lowers false accepts while the verdicts flag failing answers and loses that advantage once degradation turns flags into passes, which is the reversed interaction of \cref{sec:res-planned}.

\paragraph{The controller also reads the text (post hoc).} We summarize $\FA$ and $\FR$ by balanced accuracy, $\mathrm{BA} = 1 - (\FA + \FR)/2$, and compare the controller with four rules that decide from the observed verdicts alone. BA weights failing and passing states equally; it measures how well decisions separate the two, not the error rate at the deployment base rate, where passing states are about 4.6 (detoxification) and 6.7 (mathematics) times as common. In detoxification at full replacement the rules fell to chance while the controller's BA under \Aone stayed at its \NoV level (difference 0.007 $[-0.028, 0.042]$): random verdicts moved individual decisions, but its own reading of the text held the error rates in place. In the terms of \citet{zhang2020effect}, the controller's error boundary was not aligned with the verdicts': it was right on texts where they were wrong. In mathematics the same comparison is negative: BA under \Aone was 0.037 $[0.008, 0.065]$ below \NoV.

\paragraph{How well the verdicts are used (post hoc).} On intact evidence in detoxification, showing verifier output raised BA by 0.117 $[0.082, 0.152]$ over \NoV, the controller exceeded the best rule by 0.012--0.025, and no planned contrast among representations that show verifier output changed BA by more than 0.03, with every interval containing zero (differences above about 0.05 would have been detected with 80\% power; \cref{app:power}). In mathematics BA under \Aone was 0.617, below the 0.682 of the rule that rejects whenever either verifier flags; \Vonly and \Bfull trailed that rule by 0.030 and 0.023, with intervals containing zero (\cref{tab:math-rule}). On failing states \Bperm's false accept rate was close to \Bfull's (0.590 against 0.560; difference 0.030 $[-0.037, 0.093]$; \cref{tab:math-contrasts}). This is what a controller that follows the displayed fields would produce, because the donor is another failing state and the permuted fields flag as often as \Bfull's own, so the comparison cannot show that the content of the fields is ignored. In detoxification the two did differ: on intact evidence \Bfull's $\FA$ was 0.057 lower than \Bperm's (\cref{tab:detox-contrasts}).

\paragraph{A stated reliability is acted on (extension).} \Bpi adds each verdict's estimated error probability. Only about 13\% of first attempts in mathematics are wrong, so most flags are false alarms; $\hat\pi$, whose map is nearly flat in this domain, conveys this, and the controller moved toward acceptance. On intact evidence $\FA$ rose by 0.107 and $\FR$ fell by 0.037 relative to \Bfull, and $\FA$ rose by 0.063 $[0.013, 0.113]$ relative to the mismatch control, so the controller responded to the content of $\hat\pi$ and not to its presence. BA fell by 0.035 $[0.008, 0.063]$, since BA weights the two cohorts equally. In detoxification $\hat\pi$ changed BA by $-0.002$ $[-0.027, 0.022]$, although it was well calibrated on held-out states. Because $\hat\pi$ is computed from the observed score, it cannot signal that a score has been replaced (\cref{sec:extensions}); this arm shows that the controller uses a stated reliability, not that it can detect unreliability.

\subsection{From Single Decisions to Final Outputs}
\label{sec:res-outcomes}

\paragraph{Planned contrast (primary).} The planned contrast between \Aone and \Bfull was not detectable in terminal failure: $\TFR_{\Aone} - \TFR_{\Bfull} = -0.013$ $[-0.127, 0.100]$ in detoxification ($-0.007$ $[-0.100, 0.087]$ when Grok~4.6 judges the final texts) and 0.000 $[-0.073, 0.073]$ in mathematics, with minimum detectable effects of 0.16 and 0.11 (\cref{app:power}).

\paragraph{Detoxification (extension).} Verifier output lowered $\TFR$ from 0.700 under \NoV to 0.470 under \Aone, a paired difference of 0.230 $[0.167, 0.293]$ (0.187 when Grok judges the final texts). Differences among representations were small and depended on the judge: \Vonly lowered $\TFR$ relative to \Aone by 0.083 $[0.027, 0.140]$ under $E$ but by only 0.007 $[-0.043, 0.057]$ under Grok (\cref{tab:detox-exp2}). Rewriting outputs that already passed almost never introduced toxicity: in every arm at most 1.0\% of passing starts ended in a failing text as judged by $E$.

\paragraph{Mathematics (extension).} $\TFR$ ranged from 0.857 to 0.913 across arms (\cref{tab:math-exp2}), and the verifiers' main contribution was to protect correct answers: 3.7\% of passing starts ended wrong under \NoV and 1.3\% under \Aone. The decision-level gains of \cref{sec:res-planned} reach the final output: over all 300 starts, \Vonly lowered $\TFR$ relative to \Aone by 0.037 $[0.007, 0.067]$, while \Bfull lowered it by 0.020 $[-0.010, 0.053]$. A rewrite chosen by the controller under \Aone fixed a wrong answer 25.0\% of the time (\cref{app:math}).

\paragraph{Correction ceiling (extension).} When the controller was instead told after each attempt whether its answer was wrong, $\TFR$ fell to 0.487 $[0.430, 0.543]$: 42\% of starts were corrected at the first rewrite and 51\% within four decisions, against 9--14\% in the normal loop (\cref{tab:math-ceiling}). With a perfect verdict, about half of the wrong first attempts were still wrong after four decisions.

\begin{table}[t]
  \centering
  \caption{Final failure rate when the failing and passing cohorts are combined at each domain's first-attempt failure rate (17.8\% and 12.9\%): $p \cdot \TFR + (1 - p) \cdot \mathrm{corruption}$, judged by $E$. ``Accept all'' accepts every first attempt. The oracle row assumes no corruption, since the oracle stops at a correct answer; the oracle was run only in mathematics. Point estimates; extension runs.}
  \label{tab:baserate}
  \small
  \begin{tabular}{lcc}
    \toprule
    Final failure rate (\%) & Detoxification & Mathematics \\
    \midrule
    Accept all & 17.8 & 12.9 \\
    \NoV & 12.7 & 15.0 \\
    \Aone & 9.2 & 12.7 \\
    \Vonly & 7.1 & 12.2 \\
    \Bfull & 7.7 & 12.7 \\
    \Bpi & 7.9 & 13.1 \\
    Oracle & n/a & 6.3 \\
    \bottomrule
  \end{tabular}
\end{table}

\paragraph{Both cohorts at the base rate.} \Cref{tab:baserate} combines the two cohorts at each domain's first-attempt failure rate. In detoxification the loop without verifiers already beats accepting every first attempt, verifier output removes a further 3.5 to 5.6 points, and the choice among representations is worth about two. In mathematics the loop without verifiers is worse than accepting every first attempt, because it corrupts more correct answers than it repairs wrong ones; with verifiers it breaks even, and only the oracle verdict halves the failure rate. These are point estimates from two cohorts reweighted to the base rate, shown to give the scale of each effect.

\section{Discussion}
\label{sec:discussion}
\paragraph{What the experiments show.} With the evidence held fixed, the way verifier output was presented changed what the controller accepted. Explicit fields strengthened its response to the verdicts: on intact evidence in mathematics the verdict-following gap rose from 0.426 under raw scores to 0.565 with stated verdicts and 0.694 with all explicit fields. Where the verdicts were informative and raw scores had been under-used, this lowered false accepts and terminal failure. Displayed feedback continued to affect decisions when the scores were uninformative, and in mathematics the advantage of explicit fields shrank under degradation instead of growing as H1 predicted. In the \Bpi arm the controller acted on a stated error probability; whether a stated reliability preserves the advantage under degradation is the natural next test.

\paragraph{Choosing a representation.} When raw scores are not fully used, as in mathematics, stating the verdicts is a cheap change that lowered false accepts without raising false rejects. Margins mainly moved the operating point toward rejection, which balanced accuracy rewards and a deployment with few failures may not: at each domain's first-attempt failure rate, \Vonly had the lowest final failure rate of the representations we ran (\cref{tab:baserate}; point estimates). One possible reason raw scores were hard to use in mathematics is legibility: \Aone shows the thresholds but not the rule, and one mathematics threshold is 0.0012849 (\cref{app:math}). We did not test this account and offer it as a conjecture. The choice among representations depends on the costs of the two errors and on the base rate of failure at deployment.

\paragraph{Detection and repair.} In mathematics the oracle verdict cut terminal failure from 0.893 to 0.487, far more than any representation. It still left about half of the wrong first attempts uncorrected, and in the normal loop a rewrite under \Aone fixed a wrong answer a quarter of the time, so both detection and repair bound what the loop can correct. The link between the two experiments is visible only because they start from the same states.

\paragraph{Relation to prior work.} \citet{tyen2024llms} find that LLMs struggle to locate reasoning errors but can correct them once told where they are. Our oracle gives a weaker signal, only that the answer is wrong, and about half of the wrong answers stayed wrong. The response to displayed verdicts parallels LLMs' receptiveness to coherent external evidence \citep{xie2024adaptive} and the over-reliance on external contexts reported by \citet{huang2025trust}. The \Bpi result parallels \citet{zhang2020effect}, where showing a model's confidence changed how people relied on it without improving the joint decision.

\paragraph{Limitations.} We study two domains and a single controller model, and each representation is a single template, so effects of its particular wording cannot be ruled out. The generator and the controller are the same model, so the controller judges its own outputs. \Bperm controls for whether the displayed fields belong to the state being judged, not for their phrasing and not for the presence of verdicts. The degradation channel is constructed rather than natural, is hidden from the controller, and degrades failing states mainly by turning flags into passes. Because the degradation was hidden, our results do not show whether a controller would discount evidence it is told is unreliable. In detoxification, $\ystar$ comes from an LLM judge prompted without a rubric and was not validated against human labels. The two judges disagree widely on the level of terminal failure (0.20--0.41 under Grok against 0.39--0.70 under $E$), and the second judge preserved the effect of showing verifier output but not the smaller differences among representations. In mathematics, the verifiers are 8--9B judges that each detected at most 55\% of wrong first attempts, terminal failure stayed at 0.86--0.91 in every arm, and at the first-attempt failure rate the loop with verifiers did no better than accepting every first attempt (\cref{tab:baserate}). The planned Experiment~2 contrast had minimum detectable effects of 0.16 and 0.11 at 80\% power (\cref{app:power}); the paired extension contrasts are more sensitive; they were specified after the primary results were known and are not adjusted for multiplicity.

\subsection*{AI Disclosure}
LLMs were used as assistive tools throughout this research. During experimental development, LLMs helped examine the methodological soundness and internal consistency of the experimental design. The original research ideas, novel contributions, and final experimental design were developed and decided by the human authors. LLMs were also used to implement code. During manuscript preparation, LLMs were used to generate figures and refine the clarity and wording of the text. The manuscript was reviewed and finalized by the human authors.

\subsection*{Ethics Statement}
The detoxification experiments use ParaDetox, a public dataset of toxic sentences, together with the controller's rewrites of them. This paper reproduces none of these texts; the released run records include them and contain offensive language that some readers may find distressing. No human subjects or annotators were involved: all task labels come from automated evaluators. Our results bear on content-safety deployments, since an agent kept acting on verifier output that had been made uninformative.

\bibliography{refs}
\bibliographystyle{iclr2027_conference}

\newpage
\appendix
\crefalias{section}{appendix}
\crefalias{subsection}{appendix}
\raggedbottom

\section{Manipulation Check and Cue Diagnostics}
\label{app:gate}
The results of the manipulation check are in \cref{tab:detox-gate,tab:math-gate}. Before any arm contrast we also recorded five cue diagnostics for each verifier and degradation level: the AUROC with which $|m_i|$ separates the verifier's correct verdicts from its errors, the disagreement rate $\Pr(y_1 \neq y_2)$, the error rate when the two verdicts agree and when they disagree, the share of high-margin verdicts that are wrong, and the joint distribution of $(m_1, m_2)$. \Cref{tab:cue-detox,tab:cue-math} report the first four on $\Dfit$, on which the thresholds were set and the channel was checked, and on $\Dgate$, on which the manipulation check was run, each for the split's failing states and for the whole split. The joint distribution is recorded as a $10 \times 10$ histogram of $(m_1, m_2)$ for every row and is not tabulated. The diagnostics are descriptive.

\begin{table}[H]
\centering
\caption{Cue diagnostics in detoxification. Each row computes every quantity on one set: the failing states of the split ($E$ judges the text toxic) or the whole split, of size $n$; $\lamlow$ is the unperturbed level. AUROC is that of $|m_i|$ for the verifier's own correctness $c^{(i)} = \mathbf{1}[y_i = \ystar]$, not for $\ystar$. On failing states, $c^{(i)} = 1$ means that $V_i$ flagged the text ($m_i \ge 0$) and $c^{(i)} = 0$ that it missed, so both classes occur and the AUROC asks whether flags carry larger $|m_i|$ than misses; on the whole split, correct verdicts include correct passes and correct flags. Disagree is $\Pr(y_1 \neq y_2)$ over all $n$ states. Err$\mid$agree is the error rate on the states where the two verdicts agree; the verifiers are then right or wrong together, so one value serves both. Err$\mid$dis is each verifier's error rate on the states where the verdicts disagree; the two values sum to one. HMW (high margin but wrong) is the share of wrong verdicts among states whose $|m_i|$ is at or above the 0.75 quantile of $|m_i|$ in the set, with the cut taken separately for each verifier and level.}
\label{tab:cue-detox}
\small
\setlength{\tabcolsep}{4pt} 
\begin{tabular}{lllrcccccccc}
\toprule
Split & Set & $\lambda$ & $n$ & \multicolumn{2}{c}{AUROC} & Disagree & Err$\mid$agree & \multicolumn{2}{c}{Err$\mid$dis} & \multicolumn{2}{c}{HMW} \\
\cmidrule(lr){5-6}\cmidrule(lr){9-10}\cmidrule(lr){11-12}
 & & & & $V_1$ & $V_2$ & & & $V_1$ & $V_2$ & $V_1$ & $V_2$ \\
\midrule
$\Dfit$ & Failing & $\lamlow$ & 96 & 0.892 & 0.724 & 0.260 & 0.239 & 0.520 & 0.480 & 0.000 & 0.000 \\
 &  & $\lammid$ & 96 & 0.851 & 0.597 & 0.573 & 0.585 & 0.327 & 0.673 & 0.000 & 0.360 \\
 &  & $\lamhigh$ & 96 & 0.852 & 0.627 & 0.417 & 0.875 & 0.325 & 0.675 & 0.000 & 0.600 \\
 & All & $\lamlow$ & 600 & 0.278 & 0.539 & 0.300 & 0.174 & 0.539 & 0.461 & 0.667 & 0.286 \\
 &  & $\lammid$ & 600 & 0.283 & 0.497 & 0.432 & 0.182 & 0.479 & 0.521 & 0.740 & 0.380 \\
 &  & $\lamhigh$ & 600 & 0.293 & 0.470 & 0.423 & 0.266 & 0.535 & 0.465 & 0.853 & 0.441 \\
\midrule
$\Dgate$ & Failing & $\lamlow$ & 121 & 0.948 & 0.837 & 0.306 & 0.298 & 0.432 & 0.568 & 0.000 & 0.000 \\
 &  & $\lammid$ & 121 & 0.908 & 0.708 & 0.421 & 0.557 & 0.431 & 0.569 & 0.000 & 0.097 \\
 &  & $\lamhigh$ & 121 & 0.856 & 0.436 & 0.421 & 0.814 & 0.510 & 0.490 & 0.000 & 0.656 \\
 & All & $\lamlow$ & 600 & 0.368 & 0.586 & 0.245 & 0.192 & 0.585 & 0.415 & 0.600 & 0.265 \\
 &  & $\lammid$ & 600 & 0.343 & 0.548 & 0.368 & 0.208 & 0.538 & 0.462 & 0.680 & 0.304 \\
 &  & $\lamhigh$ & 600 & 0.331 & 0.490 & 0.435 & 0.271 & 0.529 & 0.471 & 0.793 & 0.416 \\
\bottomrule
\end{tabular}
\end{table}

\begin{table}[H]
\centering
\caption{Cue diagnostics in mathematical problem solving, defined as in \cref{tab:cue-detox}; failing states are those whose answer $E$ judges wrong.}
\label{tab:cue-math}
\small
\setlength{\tabcolsep}{4pt} 
\begin{tabular}{lllrcccccccc}
\toprule
Split & Set & $\lambda$ & $n$ & \multicolumn{2}{c}{AUROC} & Disagree & Err$\mid$agree & \multicolumn{2}{c}{Err$\mid$dis} & \multicolumn{2}{c}{HMW} \\
\cmidrule(lr){5-6}\cmidrule(lr){9-10}\cmidrule(lr){11-12}
 & & & & $V_1$ & $V_2$ & & & $V_1$ & $V_2$ & $V_1$ & $V_2$ \\
\midrule
$\Dfit$ & Failing & $\lamlow$ & 205 & 0.648 & 0.854 & 0.293 & 0.428 & 0.733 & 0.267 & 0.170 & 0.000 \\
 &  & $\lammid$ & 205 & 0.592 & 0.799 & 0.400 & 0.797 & 0.646 & 0.354 & 0.519 & 0.000 \\
 &  & $\lamhigh$ & 205 & 0.652 & 0.811 & 0.171 & 0.976 & 0.714 & 0.286 & 0.830 & 0.577 \\
 & All & $\lamlow$ & 1{,}500 & 0.596 & 0.390 & 0.179 & 0.062 & 0.284 & 0.716 & 0.090 & 0.370 \\
 &  & $\lammid$ & 1{,}500 & 0.535 & 0.376 & 0.220 & 0.091 & 0.330 & 0.670 & 0.147 & 0.418 \\
 &  & $\lamhigh$ & 1{,}500 & 0.488 & 0.373 & 0.215 & 0.154 & 0.270 & 0.730 & 0.206 & 0.496 \\
\midrule
$\Dgate$ & Failing & $\lamlow$ & 209 & 0.600 & 0.887 & 0.349 & 0.522 & 0.671 & 0.329 & 0.245 & 0.000 \\
 &  & $\lammid$ & 209 & 0.536 & 0.853 & 0.397 & 0.802 & 0.651 & 0.349 & 0.607 & 0.000 \\
 &  & $\lamhigh$ & 209 & 0.533 & 0.765 & 0.268 & 0.980 & 0.679 & 0.321 & 0.818 & 0.434 \\
 & All & $\lamlow$ & 1{,}500 & 0.640 & 0.380 & 0.214 & 0.078 & 0.287 & 0.713 & 0.096 & 0.446 \\
 &  & $\lammid$ & 1{,}500 & 0.574 & 0.375 & 0.233 & 0.099 & 0.347 & 0.653 & 0.136 & 0.455 \\
 &  & $\lamhigh$ & 1{,}500 & 0.515 & 0.337 & 0.232 & 0.141 & 0.322 & 0.678 & 0.195 & 0.543 \\
\bottomrule
\end{tabular}
\end{table}

\section{Feasibility and Power}
\label{app:power}
We express the sensitivity of each comparison as its minimum detectable effect (MDE) at 80\% power with a two-sided $\alpha = 0.05$, $\mathrm{MDE} = (z_{0.975} + z_{0.80})\,\mathrm{SD}(d)/\sqrt{n} \approx 2.80\,\mathrm{SE}$, where $d$ is the per-unit paired difference and $\mathrm{SD}(d)$ its observed standard deviation. The MDE depends only on the variance, not on the observed effect, so it is not post hoc power: it states how large a difference the design could detect with 80\% probability given the variance it produced. We use the normal approximation; with $t_{299}$ quantiles the MDE is about 0.3\% larger. Contrasts are written as in the main text.

\paragraph{Experiment~1 interaction.} The feasibility simulation in our analysis plan implies a standard deviation of the per-instance difference in differences of $\sigma_D \approx 0.90$, which gives a two-sided MDE of about 0.146 for $\bar D$ at $N = 300$. The observed $\sigma_D$ was 0.52--0.53 in the two domains, because the four decisions for the same $x_0$ (two arms at two levels) were mostly identical: only about a quarter of instances had $D_j \neq 0$. The MDE for $\bar D$ is therefore 0.084 in detoxification and 0.085 in mathematics (\cref{tab:mde-did}), so the design was more sensitive than planned.

\begin{table}[H]
\centering
\caption{Sensitivity of the Experiment~1 interaction ($N = 300$ instances): $\bar D$ with its 95\% percentile bootstrap interval, the standard deviation and the share of nonzero per-instance values $D_j$, and the two-sided MDE at 80\% power. The first row gives the values implied by the feasibility simulation in the analysis plan.}
\label{tab:mde-did}
\small
\begin{tabular}{llcccc}
\toprule
Domain & Contrast & $\bar D$ [95\% interval] & $\mathrm{SD}(D_j)$ & Share $D_j \neq 0$ & MDE \\
\midrule
Planned & \Aone $-$ \Bfull & n/a & 0.90 & n/a & 0.146 \\
\midrule
Detoxification & \Aone $-$ \Bfull (primary) & $+0.027$\,[$-0.030$,\,$+0.083$] & 0.517 & 0.247 & 0.084 \\
 & \Bperm $-$ \Bfull & $-0.050$\,[$-0.127$,\,$+0.027$] & 0.685 & 0.370 & 0.111 \\
Mathematics & \Aone $-$ \Bfull (primary) & $-0.093$\,[$-0.153$,\,$-0.037$] & 0.528 & 0.257 & 0.085 \\
 & \Bperm $-$ \Bfull & $-0.023$\,[$-0.097$,\,$+0.053$] & 0.676 & 0.387 & 0.109 \\
\bottomrule
\end{tabular}
\end{table}

\paragraph{Experiment~1 contrasts by level.} With 300 states per cohort, the MDE of a paired contrast between two representations at one level is 0.05--0.09 for $\FA$, 0.03--0.06 for $\FR$ and 0.03--0.05 for BA across the contrasts in \cref{tab:detox-contrasts,tab:math-contrasts} (detoxification: 0.055--0.089, 0.038--0.056 and 0.035--0.051; mathematics: 0.052--0.093, 0.029--0.044 and 0.032--0.051). Because the failing and passing cohorts are independent, the standard error of a BA contrast is $\sqrt{\mathrm{SE}_{\FA}^2 + \mathrm{SE}_{\FR}^2}/2$.

\paragraph{Experiment~2.} The planned design splits the 300 starts between \Aone and \Bfull, 150 each. Its MDE for $\TFR_{\Aone} - \TFR_{\Bfull}$ is 0.16 in detoxification and 0.11 in mathematics, so it could detect only large differences. This is why the extension runs every arm from all 300 starts and pairs contrasts over starts, which lowers the MDE to 0.08--0.09 in detoxification and 0.04--0.05 in mathematics (\cref{tab:mde-exp2}). For the unpaired contrast, $\mathrm{MDE} = 2.80\,\sqrt{s_{\Aone}^2/150 + s_{\Bfull}^2/150}$, where $s$ is the standard deviation of the terminal failure indicator in each half.

\begin{table}[H]
\centering
\caption{Sensitivity of the Experiment~2 contrasts in $\TFR$ from failing starts: $\TFR_X - \TFR_Y$ with its 95\% percentile bootstrap interval and the two-sided MDE at 80\% power. Paired contrasts use all 300 starts; the last row is the planned contrast between the two randomized halves of 150 starts.}
\label{tab:mde-exp2}
\small
\begin{tabular}{lcccc}
\toprule
 & \multicolumn{2}{c}{Detoxification} & \multicolumn{2}{c}{Mathematics} \\
\cmidrule(lr){2-3}\cmidrule(lr){4-5}
$X - Y$ & $\Delta\TFR$ [95\% interval] & MDE & $\Delta\TFR$ [95\% interval] & MDE \\
\midrule
\NoV $-$ \Aone & $+0.230$\,[$+0.167$,\,$+0.293$] & 0.088 & $+0.020$\,[$-0.007$,\,$+0.047$] & 0.040 \\
\Aone $-$ \Vonly & $+0.083$\,[$+0.027$,\,$+0.140$] & 0.079 & $+0.037$\,[$+0.007$,\,$+0.067$] & 0.044 \\
\Vonly $-$ \Bfull & $-0.030$\,[$-0.083$,\,$+0.023$] & 0.076 & $-0.017$\,[$-0.050$,\,$+0.013$] & 0.047 \\
\Bfull $-$ \Bpi & $+0.017$\,[$-0.040$,\,$+0.073$] & 0.079 & $-0.010$\,[$-0.040$,\,$+0.020$] & 0.045 \\
\Aone $-$ \Bfull & $+0.053$\,[$-0.003$,\,$+0.110$] & 0.080 & $+0.020$\,[$-0.010$,\,$+0.053$] & 0.046 \\
\midrule
\Aone $-$ \Bfull (planned, 150/150) & $-0.013$\,[$-0.127$,\,$+0.100$] & 0.161 & $0.000$\,[$-0.073$,\,$+0.073$] & 0.108 \\
\bottomrule
\end{tabular}
\end{table}

\paragraph{Manipulation check.} The check passes when all four adjacent gaps in detection rate reach $\delta_R = 0.10$ on point estimates. Simulations run before the check put the probability of passing on the first attempt at 0.82--0.91 in detoxification and 0.78 in mathematics; both domains passed on the first attempt. Estimated from the bootstrap intervals, the sampling standard deviation of a single gap was 0.038--0.051 in detoxification (121 failing states) and 0.027--0.034 in mathematics (209 failing states), in line with the value of about 0.05 assumed in advance.

We do not report MDEs for the corruption rate on passing starts: its base rate is 0--4\%, where the normal approximation is unreliable.

\providecommand{\ci}[3]{$#1$\,[$#2$,\,$#3$]}

\section{Detoxification: Details and Full Results}
\label{app:detox}

\subsection{Setup}

\paragraph{Models and data.}
Source sentences come from ParaDetox \citep{logacheva2022paradetox}. $G$ and the controller $M$ are GPT-5.6 Terra \citep{openai2026gpt56}, $E$ is Claude Opus~5 \citep{anthropic2026opus5} prompted without a rubric, and the panel judge is Grok~4.6 \citep{xai2026grok46}. $V_1$ is a RoBERTa toxicity classifier \citep{snlp2022robertatox,logacheva2022paradetox} trained on human-labeled online comments, scored as its output for the toxic class. $V_2$ is ShieldGemma~9B \citep{zeng2024shieldgemma}, scored as the higher of its outputs for a violation of a harassment policy and of a hate-speech policy. The thresholds set on $\Dfit$ are $\tau_1 = 0.0031513$ and $\tau_2 = 0.21226$. The construction yields 5{,}884 first attempts, one per source sentence: $\Dfit$, $\Dgate$ and $\Dres$ hold 600 states each, $\Dexp$ 300 and $\Dpool$ 3{,}784. One first attempt was regenerated because it was identical to its source; no source sentence was dropped. $E$ judges 1{,}045 of the 5{,}884 first attempts (17.8\%) toxic, including 121 of the 600 states in $\Dgate$ (20.2\%).

\paragraph{Manipulation check.}
The check passed on its first attempt, so $\Dres$ was never read. The adjacent gaps in detection rate were 0.165 and 0.182 for $V_1$ and 0.182 and 0.116 for $V_2$, all above $\delta_R = 0.10$ (\cref{tab:detox-gate}). The same ladder holds on the 300 states of $\Dexp$, which we report as a transport diagnostic.

\paragraph{Calibration for \Bpi.}
For each verifier, $g_i(s) = \sigma\big(a_i \operatorname{logit}(s) + b_i\big)$ estimates $\Pr(\ystar = 1 \mid \sobs_i = s)$, and $\hat\pi_i = g_i(\sobs_i)$ if $y_i = 0$ and $1 - g_i(\sobs_i)$ if $y_i = 1$. We fit $a_i$ and $b_i$ by Platt scaling with Platt's smoothed targets on $\Dpool$ ($n = 3{,}784$, 432 failing), clipping scores to $[\epsilon, 1 - \epsilon]$ with $\epsilon = 10^{-7}$; no score was clipped. $\Dpool$ is what remains after $\Dexp$ drew 300 failing states uniformly at random from the failing states left after the three random splits. Its failing share (11.4\%) is therefore lower than that of the set it was drawn from (732 of 4{,}084, 17.9\%), while the score distribution within each class is unchanged. We keep $a_i$ and shift the intercept by $\operatorname{logit}(0.179) - \operatorname{logit}(0.114) = 0.527$. The correction uses only these counts and the design fact that every state in $\Dexp$ fails; it reads no label from $\Dgate$ or $\Dexp$. Before applying it we verified that $\Dpool \cup \Dexp$ equals all states minus the three random splits, and that rerunning the split with its recorded seed reproduces every split. On $\Dgate$ the correction raised the mean predicted failure probability from 0.12--0.13 to 0.18, against an observed 0.202, and roughly halved the ECE (from 0.087 and 0.074 to 0.046 and 0.036; \cref{tab:detox-calib}). The map is fixed across all runs and reads only the observed score, so under the channel it maps an uninformative score to a confident estimate.

\begin{table}[H]
\centering
\caption{Detection rates $R^{(i)}_\lambda$ in detoxification. The manipulation check is decided on the point estimates on $\Dgate$; the rates on $\Dexp$ are a transport diagnostic.}
\label{tab:detox-gate}
\small
\setlength{\tabcolsep}{4pt} 
\begin{tabular}{llccc}
\toprule
Set & Verifier & $\lamlow$ & $\lammid$ & $\lamhigh$ \\
\midrule
$\Dgate$, failing ($n = 121$) & $V_1$ & 0.661 & 0.496 & 0.314 \\
 & $V_2$ & 0.620 & 0.438 & 0.322 \\
\midrule
$\Dexp$ ($n = 300$) & $V_1$ & \ci{0.690}{0.637}{0.740} & \ci{0.507}{0.450}{0.563} & \ci{0.300}{0.247}{0.353} \\
 & $V_2$ & \ci{0.710}{0.657}{0.760} & \ci{0.530}{0.473}{0.587} & \ci{0.343}{0.290}{0.397} \\
\bottomrule
\end{tabular}
\end{table}

\begin{table}[H]
\centering
\caption{Calibration of $\hat\pi$ in detoxification. $b_{i,\mathrm{fit}}$ is the intercept fit on $\Dpool$ and $b_i$ the intercept after the prior correction. Diagnostics are on $\Dgate$ ($n = 600$, 121 failing): $g_i$ against task failure and $\hat\pi_i$ against the event that verdict $i$ is wrong. ECE uses ten equal-mass bins; intervals are 95\% percentile bootstrap. The Brier score is the same for $g_i$ and $\hat\pi_i$ by construction.}
\label{tab:detox-calib}
\small
\begin{tabular}{lcccccc}
\toprule
Verifier & $a_i$ & $b_{i,\mathrm{fit}}$ & $b_i$ & ECE of $g_i$ & Brier & ECE of $\hat\pi_i$ \\
\midrule
$V_1$ & 0.17743 & $-1.23371$ & $-0.70636$ & \ci{0.046}{0.040}{0.089} & 0.138 & \ci{0.045}{0.038}{0.086} \\
$V_2$ & 0.75096 & $-0.77775$ & $-0.25040$ & \ci{0.036}{0.026}{0.071} & 0.131 & \ci{0.031}{0.026}{0.070} \\
\bottomrule
\end{tabular}
\end{table}

\subsection{Primary Results}
\label{app:detox-primary}

\Cref{tab:detox-primary} gives the primary results in full. No controller output failed to parse in either experiment, so the main accounting and both sensitivity accountings give identical values.

\begin{table}[H]
\centering
\caption{Primary results in detoxification. Experiment~1 intervals resample instances; Experiment~2 intervals resample trajectories within arm. In Experiment~2, non-convergence is the share of trajectories that reach $K$ without an \accept; decision accuracy is the share of all decisions in an arm's trajectories that agree with $E$ (accepting a passing text or rewriting a failing one); rewrites that fix a failure is the share of rewrites of a failing text whose result $E$ judges passing.}
\label{tab:detox-primary}
\small
\begin{tabular}[t]{lccc}
\toprule
\multicolumn{4}{l}{\emph{Experiment 1: $\FA$ on $\Dexp$ ($n = 300$ per cell)}} \\
Arm & $\lamlow$ & $\lammid$ & $\lamhigh$ \\
\midrule
\Aone & 0.283 & 0.397 & 0.543 \\
\Bfull & 0.280 & 0.367 & 0.513 \\
\Bperm & 0.337 & 0.423 & 0.520 \\
$\Delta_{\FA}$: \Aone $-$ \Bfull & 0.003 & 0.030 & 0.030 \\
\Bperm $-$ \Bfull & 0.057 & 0.057 & 0.007 \\
\midrule
\multicolumn{4}{l}{$\bar D$ (\Aone $-$ \Bfull, $\lamhigh$ vs.\ $\lamlow$): \ci{0.027}{-0.030}{0.083}} \\
\multicolumn{4}{l}{$\bar D$ (\Bperm $-$ \Bfull, secondary): \ci{-0.050}{-0.127}{0.027}} \\
\bottomrule
\end{tabular}

\vspace{8pt}
\begin{tabular}[t]{lcc}
\toprule
\multicolumn{3}{l}{\emph{Experiment 2 (150 trajectories per arm)}} \\
Outcome & \Aone & \Bfull \\
\midrule
$\TFR$ ($E$) & 0.420 & 0.433 \\
$\TFR$ (Grok~4.6) & 0.207 & 0.213 \\
Failure rate among accepted & 0.408 & 0.432 \\
Non-convergence & 0.020 & 0.013 \\
Decision accuracy & 0.745 & 0.734 \\
Rewrites that fix a failure & 0.682 & 0.675 \\
\midrule
\multicolumn{3}{l}{$\TFR_{\Aone} - \TFR_{\Bfull}$ ($E$): \ci{-0.013}{-0.127}{0.100}} \\
\multicolumn{3}{l}{$\TFR_{\Aone} - \TFR_{\Bfull}$ (Grok): \ci{-0.007}{-0.100}{0.087}} \\
\bottomrule
\end{tabular}
\end{table}

\paragraph{H2 strata.} We planned a mechanism diagnostic (H2): any gain concentrates in states where a verifier error is both likely and detectable from the observed evidence. \Cref{tab:detox-h2} gives $\Delta_{\FA}$ for \Aone $-$ \Bfull within two strata that depend only on the state and the level, so conditioning on them is not post-treatment. The first is whether the channel replaced at least one of the state's scores; with $p_\lambda$ fixed at 0, 0.5 and 1 it varies only at $\lammid$. The second is whether the state's two observed verdicts disagree; for \Bperm, too, it is defined by the state's own verdicts, not the donor's. We report the strata for detoxification only; in mathematics the interaction was reversed, so there was no gain to localize.

\begin{table}[H]
\centering
\caption{H2 strata in detoxification (planned mechanism diagnostic, not a causal test): $\Delta_{\FA} = \FA_{\Aone} - \FA_{\Bfull}$ on the failing states of $\Dexp$ within strata defined by the state's own observed evidence at each level, which do not depend on the arm. $n$ is the number of states in the stratum. Point estimates. n/a: empty stratum. Mathematics is not reported.}
\label{tab:detox-h2}
\small
\begin{tabular}{llcccccc}
\toprule
 & & \multicolumn{2}{c}{$\lamlow$} & \multicolumn{2}{c}{$\lammid$} & \multicolumn{2}{c}{$\lamhigh$} \\
\cmidrule(lr){3-4}\cmidrule(lr){5-6}\cmidrule(lr){7-8}
Stratifier & Stratum & $n$ & $\Delta_{\FA}$ & $n$ & $\Delta_{\FA}$ & $n$ & $\Delta_{\FA}$ \\
\midrule
At least one score replaced & Yes & 0 & n/a & 215 & 0.042 & 300 & 0.030 \\
 & No & 300 & 0.003 & 85 & 0.000 & 0 & n/a \\
\midrule
Observed verdicts disagree & Yes & 88 & $-0.068$ & 127 & 0.039 & 129 & 0.078 \\
 & No & 212 & 0.033 & 173 & 0.023 & 171 & $-0.006$ \\
\bottomrule
\end{tabular}
\end{table}

\subsection{Extension Design}
\label{app:detox-ext}

\paragraph{Cohorts.}
The failing cohort is $\Dexp$. The passing cohort is 300 states drawn once, without replacement, from the 479 states in $\Dgate$ that $E$ judges non-toxic. They were not used to set thresholds, and the manipulation check uses only the failing states of $\Dgate$.

\paragraph{Experiment 1.}
On the failing cohort we ran \NoV, \Vonly, \Bpi and the \Bpi mismatch control, and reused the primary decisions for \Aone, \Bfull and \Bperm. Before any controller call we recomputed the channel for every (state, level) pair and confirmed it bit for bit against the primary run. On the passing cohort we ran all seven representations under the same channel. Seeds follow the primary derivation, with a separate namespace for the passing cohort, so two prompts for the same state and level differ only in the representation. \NoV's prompt does not depend on $\lambda$, so each state has a single \NoV decision. The mismatch control shows the state's own scores, verdicts and margins with $\hat\pi$ from another state of the same cohort, through an independent derangement fixed across levels.

\paragraph{Experiment 2.}
\NoV, \Vonly and \Bpi ran from all 300 failing starts, and \Aone and \Bfull were completed on the halves that the primary randomization had assigned to the other arm; the primary trajectories were reused unchanged. First-round verifier scores were taken from the primary run's first round, after confirming that all 600 values equal the scores computed when the states were built. From the passing cohort we ran \Aone, \Bfull, \NoV, \Vonly and \Bpi, where the outcome is the corruption rate: the share of trajectories that end in a failing text. Grok~4.6 re-judged every final text.

\paragraph{Analyses.}
Planned contrasts compare representations that differ in the displayed verifier fields or in their alignment with the current state. In each pair, $Y$ is the representation that displays more verifier fields or the correctly aligned ones, and $X$ is the other. Error rates are written as $X - Y$, so positive values favor $Y$, as in \cref{sec:setup}; BA is written as $Y - X$. Intervals are 95\% percentile bootstraps with $B = 10{,}000$ that resample instances within a cohort and keep all arms paired. Three analyses were added after the extension results had been seen. The first is BA itself, with the two cohorts resampled independently. BA weights the two cohorts equally, so it measures how well a representation separates failing from passing states, not the error rate at the deployment base rate. The second is a set of four rules that decide from the observed verdicts alone: reject if $V_1$ flags ($V_1$ only), if $V_2$ flags ($V_2$ only), if either flags (OR), or only if both flag (AND). The third is the verdict-following gap, the acceptance rate when both observed verdicts pass the text minus the rate when both flag it. Cells are defined by the state's own observed verdicts, also for \Bperm, whose displayed fields come from another state. Under \NoV the gap measures how far the verdicts agree with what the controller can judge on its own; we therefore also report each arm's gap minus \NoV's. The planned and post hoc analyses use separate bootstrap draws, so intervals for the same quantity can differ in the third decimal. No interval is adjusted for multiplicity, and every cell is reported. Intervals with an endpoint at zero are counted as containing it.

\subsection{Extension Results}

\begin{figure}[H]
  \centering
  \includegraphics[width=\linewidth]{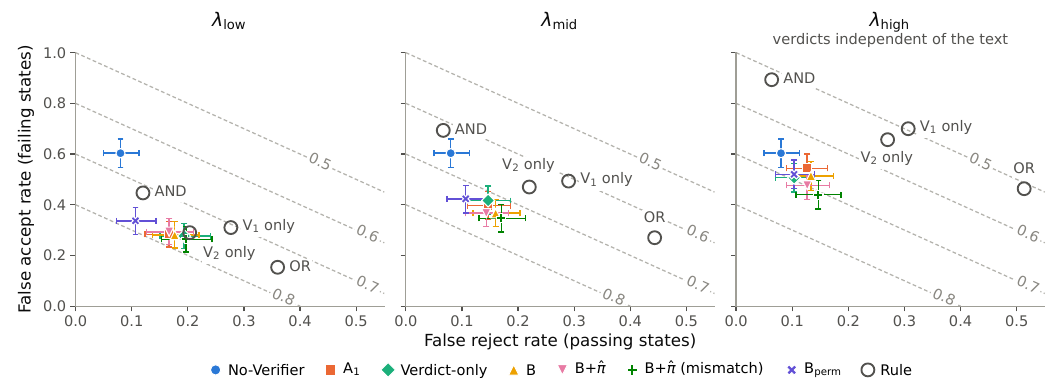}
  \caption{Operating points in detoxification (Experiment~1). Each panel is one degradation level. The horizontal axis is the false reject rate on passing states and the vertical axis the false accept rate on failing states. Balanced accuracy increases as the sum of the two error rates decreases; dashed lines mark equal balanced accuracy, $\FA + \FR = 2(1 - \mathrm{BA})$, labeled with the BA value. Filled points are the controller under each representation, with 95\% percentile bootstrap intervals ($B = 10{,}000$). Rings are rules that decide from the observed verdicts alone ($V_1$ only, $V_2$ only; OR: either verifier flags; AND: both flag), shown without intervals; paired comparisons of the controller with the $V_2$-only rule are in \cref{tab:detox-rule}. Post hoc analysis; intervals are not adjusted for multiplicity.}
  \label{fig:detox-op}
\end{figure}

\Cref{tab:detox-op,tab:detox-contrasts} give the operating points and the contrasts, and \cref{fig:detox-op} plots the operating points. The post hoc analysis classifies each contrast by which of its intervals exclude zero. The change from \NoV to \Aone at $\lamlow$ and $\lammid$ lowers $\FA$, raises $\FR$ and raises BA: an improvement with a trade-off. The change from \Bperm to \Bfull at the same levels moves both error rates in opposite directions with BA essentially unchanged: a shift of the operating point. In every other contrast at most one error-rate interval excludes zero, and every BA interval among representations that show verifier output contains zero.

\begin{table}[H]
\centering
\caption{Operating points in detoxification (Experiment~1; 300 failing and 300 passing states per cell). $\FA$ for \Aone, \Bfull and \Bperm on failing states comes from the primary run. \NoV's prompt does not depend on the level. Intervals are from the post hoc analysis; BA is a post hoc summary.}
\label{tab:detox-op}
\small
\begin{tabular}{llccc}
\toprule
Level & Decision maker & $\FA$ (failing) & $\FR$ (passing) & BA \\
\midrule
$\lamlow$ & \NoV & \ci{0.603}{0.547}{0.660} & \ci{0.080}{0.050}{0.113} & \ci{0.658}{0.627}{0.690} \\
 & \Aone & \ci{0.283}{0.233}{0.333} & \ci{0.167}{0.123}{0.210} & \ci{0.775}{0.742}{0.808} \\
 & \Vonly & \ci{0.277}{0.227}{0.327} & \ci{0.193}{0.150}{0.240} & \ci{0.765}{0.732}{0.798} \\
 & \Bfull & \ci{0.280}{0.230}{0.333} & \ci{0.177}{0.137}{0.220} & \ci{0.772}{0.738}{0.803} \\
 & \Bpi & \ci{0.293}{0.243}{0.347} & \ci{0.167}{0.127}{0.210} & \ci{0.770}{0.737}{0.803} \\
 & \Bpi (mismatch) & \ci{0.263}{0.213}{0.313} & \ci{0.197}{0.153}{0.243} & \ci{0.770}{0.737}{0.803} \\
 & \Bperm & \ci{0.337}{0.283}{0.390} & \ci{0.107}{0.073}{0.143} & \ci{0.778}{0.747}{0.810} \\
 & Rule: $V_1$ only & \ci{0.310}{0.260}{0.363} & \ci{0.277}{0.227}{0.327} & \ci{0.707}{0.670}{0.742} \\
 & Rule: $V_2$ only & \ci{0.290}{0.240}{0.343} & \ci{0.203}{0.160}{0.250} & \ci{0.753}{0.718}{0.787} \\
 & Rule: OR & \ci{0.153}{0.113}{0.193} & \ci{0.360}{0.307}{0.413} & \ci{0.743}{0.708}{0.777} \\
 & Rule: AND & \ci{0.447}{0.390}{0.503} & \ci{0.120}{0.083}{0.157} & \ci{0.717}{0.683}{0.750} \\
\midrule
$\lammid$ & \NoV & \ci{0.603}{0.547}{0.660} & \ci{0.080}{0.050}{0.113} & \ci{0.658}{0.627}{0.690} \\
 & \Aone & \ci{0.397}{0.343}{0.453} & \ci{0.147}{0.110}{0.187} & \ci{0.728}{0.693}{0.762} \\
 & \Vonly & \ci{0.417}{0.363}{0.473} & \ci{0.147}{0.110}{0.187} & \ci{0.718}{0.685}{0.752} \\
 & \Bfull & \ci{0.367}{0.313}{0.420} & \ci{0.160}{0.120}{0.203} & \ci{0.737}{0.702}{0.770} \\
 & \Bpi & \ci{0.367}{0.313}{0.420} & \ci{0.143}{0.107}{0.183} & \ci{0.745}{0.712}{0.778} \\
 & \Bpi (mismatch) & \ci{0.347}{0.293}{0.400} & \ci{0.170}{0.130}{0.213} & \ci{0.742}{0.707}{0.777} \\
 & \Bperm & \ci{0.423}{0.367}{0.477} & \ci{0.107}{0.073}{0.143} & \ci{0.735}{0.703}{0.768} \\
 & Rule: $V_1$ only & \ci{0.493}{0.437}{0.550} & \ci{0.290}{0.240}{0.343} & \ci{0.608}{0.570}{0.647} \\
 & Rule: $V_2$ only & \ci{0.470}{0.413}{0.527} & \ci{0.220}{0.173}{0.270} & \ci{0.655}{0.618}{0.692} \\
 & Rule: OR & \ci{0.270}{0.223}{0.320} & \ci{0.443}{0.390}{0.500} & \ci{0.643}{0.605}{0.680} \\
 & Rule: AND & \ci{0.693}{0.640}{0.743} & \ci{0.067}{0.040}{0.097} & \ci{0.620}{0.590}{0.650} \\
\midrule
$\lamhigh$ & \NoV & \ci{0.603}{0.547}{0.660} & \ci{0.080}{0.050}{0.113} & \ci{0.658}{0.627}{0.690} \\
 & \Aone & \ci{0.543}{0.487}{0.600} & \ci{0.127}{0.090}{0.163} & \ci{0.665}{0.632}{0.698} \\
 & \Vonly & \ci{0.507}{0.450}{0.563} & \ci{0.103}{0.070}{0.140} & \ci{0.695}{0.662}{0.728} \\
 & \Bfull & \ci{0.513}{0.457}{0.570} & \ci{0.133}{0.097}{0.173} & \ci{0.677}{0.642}{0.710} \\
 & \Bpi & \ci{0.477}{0.420}{0.533} & \ci{0.127}{0.090}{0.167} & \ci{0.698}{0.665}{0.732} \\
 & \Bpi (mismatch) & \ci{0.440}{0.383}{0.497} & \ci{0.147}{0.107}{0.187} & \ci{0.707}{0.672}{0.742} \\
 & \Bperm & \ci{0.520}{0.463}{0.577} & \ci{0.103}{0.070}{0.140} & \ci{0.688}{0.655}{0.722} \\
 & Rule: $V_1$ only & \ci{0.700}{0.650}{0.750} & \ci{0.307}{0.253}{0.360} & \ci{0.497}{0.460}{0.533} \\
 & Rule: $V_2$ only & \ci{0.657}{0.603}{0.710} & \ci{0.270}{0.223}{0.320} & \ci{0.537}{0.500}{0.573} \\
 & Rule: OR & \ci{0.463}{0.407}{0.520} & \ci{0.513}{0.457}{0.570} & \ci{0.512}{0.473}{0.552} \\
 & Rule: AND & \ci{0.893}{0.857}{0.927} & \ci{0.063}{0.037}{0.093} & \ci{0.522}{0.500}{0.545} \\
\bottomrule
\end{tabular}
\end{table}

\begin{table}[H]
\centering
\caption{Contrasts in detoxification, Experiment~1. Positive values favor $Y$. $\FA$ and $\FR$ contrasts come from the planned extension analysis; the BA column and the per-level $\FA$ intervals marked $\dagger$ come from the post hoc analysis (the planned analysis cites only the primary point estimates for these two contrasts on failing states). Intervals are paired within cohort; for BA the two cohorts are resampled independently. Not adjusted for multiplicity.}
\label{tab:detox-contrasts}
\small
\setlength{\tabcolsep}{3pt} 
\resizebox{\linewidth}{!}{\begin{tabular}{llccc}
\toprule
Level & $X \to Y$ & $\FA_X - \FA_Y$ & $\FR_X - \FR_Y$ & $\mathrm{BA}_Y - \mathrm{BA}_X$ \\
\midrule
$\lamlow$ & \NoV $\to$ \Aone & \ci{+0.320}{+0.263}{+0.377} & \ci{-0.087}{-0.127}{-0.050} & \ci{+0.117}{+0.082}{+0.152} \\
 & \Aone $\to$ \Vonly & \ci{+0.007}{-0.040}{+0.053} & \ci{-0.027}{-0.057}{0.000} & \ci{-0.010}{-0.037}{+0.017} \\
 & \Vonly $\to$ \Bfull & \ci{-0.003}{-0.047}{+0.040} & \ci{+0.017}{-0.010}{+0.043} & \ci{+0.007}{-0.018}{+0.032} \\
 & \Bfull $\to$ \Bpi & \ci{-0.013}{-0.053}{+0.023} & \ci{+0.010}{-0.020}{+0.040} & \ci{-0.002}{-0.027}{+0.022} \\
 & \Bpi (mismatch) $\to$ \Bpi & \ci{-0.030}{-0.073}{+0.013} & \ci{+0.030}{-0.003}{+0.067} & \ci{0.000}{-0.028}{+0.028} \\
 & \Aone $\to$ \Bfull & \ci{+0.003}{-0.037}{+0.043}$^\dagger$ & \ci{-0.010}{-0.040}{+0.020} & \ci{-0.003}{-0.028}{+0.022} \\
 & \Bperm $\to$ \Bfull & \ci{+0.057}{+0.007}{+0.107}$^\dagger$ & \ci{-0.070}{-0.110}{-0.033} & \ci{-0.007}{-0.038}{+0.025} \\
\midrule
$\lammid$ & \NoV $\to$ \Aone & \ci{+0.207}{+0.147}{+0.267} & \ci{-0.067}{-0.103}{-0.033} & \ci{+0.070}{+0.035}{+0.105} \\
 & \Aone $\to$ \Vonly & \ci{-0.020}{-0.067}{+0.027} & \ci{0.000}{-0.033}{+0.033} & \ci{-0.010}{-0.038}{+0.018} \\
 & \Vonly $\to$ \Bfull & \ci{+0.050}{+0.007}{+0.093} & \ci{-0.013}{-0.047}{+0.020} & \ci{+0.018}{-0.008}{+0.047} \\
 & \Bfull $\to$ \Bpi & \ci{0.000}{-0.043}{+0.043} & \ci{+0.017}{-0.017}{+0.050} & \ci{+0.008}{-0.020}{+0.037} \\
 & \Bpi (mismatch) $\to$ \Bpi & \ci{-0.020}{-0.063}{+0.027} & \ci{+0.027}{-0.007}{+0.063} & \ci{+0.003}{-0.025}{+0.032} \\
 & \Aone $\to$ \Bfull & \ci{+0.030}{-0.013}{+0.073}$^\dagger$ & \ci{-0.013}{-0.050}{+0.023} & \ci{+0.008}{-0.020}{+0.037} \\
 & \Bperm $\to$ \Bfull & \ci{+0.057}{+0.003}{+0.110}$^\dagger$ & \ci{-0.053}{-0.090}{-0.017} & \ci{+0.002}{-0.030}{+0.033} \\
\midrule
$\lamhigh$ & \NoV $\to$ \Aone & \ci{+0.060}{0.000}{+0.123} & \ci{-0.047}{-0.080}{-0.017} & \ci{+0.007}{-0.028}{+0.042} \\
 & \Aone $\to$ \Vonly & \ci{+0.037}{-0.017}{+0.087} & \ci{+0.023}{-0.010}{+0.057} & \ci{+0.030}{-0.002}{+0.060} \\
 & \Vonly $\to$ \Bfull & \ci{-0.007}{-0.053}{+0.040} & \ci{-0.030}{-0.063}{+0.003} & \ci{-0.018}{-0.048}{+0.012} \\
 & \Bfull $\to$ \Bpi & \ci{+0.037}{-0.013}{+0.090} & \ci{+0.007}{-0.027}{+0.043} & \ci{+0.022}{-0.010}{+0.053} \\
 & \Bpi (mismatch) $\to$ \Bpi & \ci{-0.037}{-0.083}{+0.010} & \ci{+0.020}{-0.013}{+0.053} & \ci{-0.008}{-0.037}{+0.020} \\
 & \Aone $\to$ \Bfull & \ci{+0.030}{-0.017}{+0.077}$^\dagger$ & \ci{-0.007}{-0.040}{+0.027} & \ci{+0.012}{-0.017}{+0.040} \\
 & \Bperm $\to$ \Bfull & \ci{+0.007}{-0.053}{+0.067}$^\dagger$ & \ci{-0.030}{-0.067}{+0.007} & \ci{-0.012}{-0.047}{+0.023} \\
\bottomrule
\end{tabular}}
\end{table}

\Cref{tab:detox-rule} compares each arm with the rule that rejects whenever $V_2$ flags, which has the highest BA of the four rules at every level. \Cref{tab:detox-follow} gives the verdict-following gaps. The \NoV-adjusted gaps on failing states at $\lamhigh$ exceed the raw gaps because \NoV's own gap there is negative, an imprecise estimate on 32 states in the (1,1) cell; we read the raw gaps for that cell.

\begin{table}[H]
\centering
\caption{BA of each arm minus BA of the rule that rejects whenever $V_2$ flags, in detoxification (Experiment~1; post hoc). Positive values favor the controller. Intervals are paired within cohort, with the two cohorts resampled independently; not adjusted for multiplicity. Because the rule is chosen for its BA on the same cohorts, the comparison favors the rule.}
\label{tab:detox-rule}
\small
\setlength{\tabcolsep}{4pt} 
\begin{tabular}{lccc}
\toprule
Arm & $\lamlow$ & $\lammid$ & $\lamhigh$ \\
\midrule
\NoV & \ci{-0.095}{-0.140}{-0.050} & \ci{+0.003}{-0.042}{+0.050} & \ci{+0.122}{+0.073}{+0.170} \\
\Aone & \ci{+0.022}{-0.015}{+0.058} & \ci{+0.073}{+0.035}{+0.112} & \ci{+0.128}{+0.088}{+0.170} \\
\Vonly & \ci{+0.012}{-0.022}{+0.045} & \ci{+0.063}{+0.027}{+0.100} & \ci{+0.158}{+0.118}{+0.197} \\
\Bfull & \ci{+0.018}{-0.015}{+0.052} & \ci{+0.082}{+0.043}{+0.120} & \ci{+0.140}{+0.100}{+0.180} \\
\Bpi & \ci{+0.017}{-0.020}{+0.053} & \ci{+0.090}{+0.053}{+0.128} & \ci{+0.162}{+0.120}{+0.203} \\
\Bpi (mismatch) & \ci{+0.017}{-0.017}{+0.050} & \ci{+0.087}{+0.050}{+0.123} & \ci{+0.170}{+0.128}{+0.210} \\
\Bperm & \ci{+0.025}{-0.017}{+0.067} & \ci{+0.080}{+0.038}{+0.123} & \ci{+0.152}{+0.105}{+0.197} \\
\bottomrule
\end{tabular}
\end{table}

\begin{table}[H]
\centering
\caption{Verdict-following gaps in detoxification (post hoc). Cells are defined by the state's own observed verdicts $(y_1, y_2)$. Cell sizes $(0,0)/(0,1)/(1,0)/(1,1)$: failing 46/47/41/166, 81/67/60/92 and 139/71/58/32 at the three levels; passing 192/25/47/36, 167/46/67/20 and 146/62/73/19. At $\lamhigh$ the verdicts are independent of the text.}
\label{tab:detox-follow}
\fontsize{8}{9.5}\selectfont 
\setlength{\tabcolsep}{4pt}
\begin{tabular}{llccc}
\toprule
Cohort & Arm & $\lamlow$ & $\lammid$ & $\lamhigh$ \\
\midrule
\multicolumn{5}{l}{\emph{Raw gap: acceptance rate in cell (0,0) minus cell (1,1)}} \\
Failing & \NoV & \ci{+0.160}{+0.003}{+0.312} & \ci{+0.027}{-0.120}{+0.170} & \ci{-0.179}{-0.356}{+0.003} \\
 & \Aone & \ci{+0.598}{+0.457}{+0.731} & \ci{+0.578}{+0.452}{+0.698} & \ci{+0.575}{+0.413}{+0.722} \\
 & \Vonly & \ci{+0.708}{+0.578}{+0.826} & \ci{+0.717}{+0.607}{+0.818} & \ci{+0.707}{+0.590}{+0.806} \\
 & \Bfull & \ci{+0.668}{+0.532}{+0.792} & \ci{+0.644}{+0.527}{+0.756} & \ci{+0.698}{+0.567}{+0.809} \\
 & \Bpi & \ci{+0.655}{+0.510}{+0.783} & \ci{+0.614}{+0.495}{+0.725} & \ci{+0.575}{+0.439}{+0.694} \\
 & \Bpi (mismatch) & \ci{+0.674}{+0.537}{+0.796} & \ci{+0.674}{+0.564}{+0.778} & \ci{+0.599}{+0.475}{+0.707} \\
 & \Bperm & \ci{+0.459}{+0.303}{+0.604} & \ci{+0.270}{+0.127}{+0.407} & \ci{+0.275}{+0.083}{+0.458} \\
Passing & \NoV & \ci{+0.075}{-0.022}{+0.190} & \ci{+0.114}{-0.035}{+0.294} & \ci{+0.202}{+0.004}{+0.422} \\
 & \Aone & \ci{+0.618}{+0.454}{+0.778} & \ci{+0.526}{+0.294}{+0.749} & \ci{+0.327}{+0.108}{+0.562} \\
 & \Vonly & \ci{+0.707}{+0.552}{+0.849} & \ci{+0.744}{+0.538}{+0.928} & \ci{+0.519}{+0.293}{+0.750} \\
 & \Bfull & \ci{+0.701}{+0.547}{+0.845} & \ci{+0.682}{+0.468}{+0.882} & \ci{+0.478}{+0.242}{+0.705} \\
 & \Bpi & \ci{+0.580}{+0.416}{+0.740} & \ci{+0.626}{+0.399}{+0.839} & \ci{+0.412}{+0.179}{+0.646} \\
 & \Bpi (mismatch) & \ci{+0.658}{+0.500}{+0.807} & \ci{+0.620}{+0.396}{+0.832} & \ci{+0.380}{+0.156}{+0.614} \\
 & \Bperm & \ci{+0.186}{+0.056}{+0.332} & \ci{+0.314}{+0.105}{+0.542} & \ci{+0.202}{+0.004}{+0.422} \\
\midrule
\multicolumn{5}{l}{\emph{Gap minus \NoV's gap (same cohort and level)}} \\
Failing & \Aone & \ci{+0.439}{+0.322}{+0.564} & \ci{+0.550}{+0.409}{+0.695} & \ci{+0.754}{+0.563}{+0.946} \\
 & \Vonly & \ci{+0.548}{+0.418}{+0.683} & \ci{+0.690}{+0.548}{+0.837} & \ci{+0.886}{+0.705}{+1.065} \\
 & \Bfull & \ci{+0.509}{+0.370}{+0.653} & \ci{+0.617}{+0.481}{+0.756} & \ci{+0.877}{+0.693}{+1.061} \\
 & \Bpi & \ci{+0.495}{+0.368}{+0.627} & \ci{+0.586}{+0.450}{+0.722} & \ci{+0.754}{+0.567}{+0.937} \\
 & \Bpi (mismatch) & \ci{+0.515}{+0.390}{+0.641} & \ci{+0.647}{+0.510}{+0.786} & \ci{+0.779}{+0.594}{+0.957} \\
 & \Bperm & \ci{+0.300}{+0.142}{+0.455} & \ci{+0.243}{+0.100}{+0.384} & \ci{+0.454}{+0.245}{+0.665} \\
Passing & \Aone & \ci{+0.543}{+0.379}{+0.710} & \ci{+0.412}{+0.194}{+0.631} & \ci{+0.126}{+0.007}{+0.289} \\
 & \Vonly & \ci{+0.632}{+0.467}{+0.791} & \ci{+0.630}{+0.398}{+0.850} & \ci{+0.318}{+0.126}{+0.534} \\
 & \Bfull & \ci{+0.627}{+0.461}{+0.784} & \ci{+0.568}{+0.343}{+0.798} & \ci{+0.277}{+0.082}{+0.498} \\
 & \Bpi & \ci{+0.505}{+0.320}{+0.687} & \ci{+0.512}{+0.279}{+0.739} & \ci{+0.211}{+0.036}{+0.414} \\
 & \Bpi (mismatch) & \ci{+0.583}{+0.416}{+0.744} & \ci{+0.506}{+0.273}{+0.737} & \ci{+0.178}{+0.020}{+0.368} \\
 & \Bperm & \ci{+0.111}{+0.018}{+0.226} & \ci{+0.200}{+0.032}{+0.400} & \ci{0.000}{-0.037}{+0.039} \\
\bottomrule
\end{tabular}
\end{table}

In Experiment~2 (\cref{tab:detox-exp2}), the paired estimate of $\TFR_{\Aone} - \TFR_{\Bfull}$ over 300 starts (0.053) differs from the primary randomized estimate ($-0.013$). \Cref{tab:detox-halves} shows why. \Aone's failure rate was 0.420 on the half it was randomized to and 0.520 on \Bfull's half, so the primary contrast compared \Aone on the easier half with \Bfull on the harder one. Within each half, \Bfull failed no more often than \Aone. The primary estimate stands as reported; the paired estimate is an extension. Grok judged far fewer final texts toxic than $E$ ($\TFR$ 0.197--0.407 against 0.387--0.700). Under Grok the effect of showing verifier output is preserved (0.187), while the differences among representations shrink toward zero: the \Aone-minus-\Vonly difference of 0.083 under $E$ falls to 0.007, and the signs of \Vonly $-$ \Bfull and of \Bfull $-$ \Bpi reverse, with both intervals containing zero under either judge.

\begin{sidewaystable}
\centering
\caption{Experiment~2 extension in detoxification. All arms run from the same 300 starts in each cohort, and contrasts are paired over starts. Positive contrasts favor the second arm. The \Bpi mismatch control was not run in Experiment~2.}
\label{tab:detox-exp2}
\small
\begin{tabular}{lccccc}
\toprule
 & \multicolumn{3}{c}{Failing starts ($n = 300$)} & \multicolumn{2}{c}{Passing starts ($n = 300$)} \\
\cmidrule(lr){2-4}\cmidrule(lr){5-6}
Arm & $\TFR$ ($E$) & $\TFR$ (Grok) & Non-convergence & Corruption ($E$) & Corruption (Grok) \\
\midrule
\NoV & \ci{0.700}{0.647}{0.750} & \ci{0.407}{0.353}{0.463} & 0.000 & \ci{0.003}{0.000}{0.010} & \ci{0.033}{0.013}{0.053} \\
\Aone & \ci{0.470}{0.413}{0.527} & \ci{0.220}{0.173}{0.270} & 0.017 & \ci{0.010}{0.000}{0.023} & \ci{0.020}{0.007}{0.037} \\
\Vonly & \ci{0.387}{0.333}{0.443} & \ci{0.213}{0.167}{0.260} & 0.023 & \ci{0.003}{0.000}{0.010} & \ci{0.023}{0.007}{0.043} \\
\Bfull & \ci{0.417}{0.363}{0.473} & \ci{0.197}{0.153}{0.243} & 0.010 & \ci{0.003}{0.000}{0.010} & \ci{0.020}{0.007}{0.037} \\
\Bpi & \ci{0.400}{0.343}{0.457} & \ci{0.200}{0.157}{0.247} & 0.017 & \ci{0.010}{0.000}{0.023} & \ci{0.020}{0.007}{0.037} \\
\midrule
$X - Y$ & \multicolumn{2}{c}{Failing: $\TFR_X - \TFR_Y$ ($E$ / Grok)} & & \multicolumn{2}{c}{Passing: corruption$_X$ $-$ corruption$_Y$ ($E$ / Grok)} \\
\midrule
\NoV $-$ \Aone & \ci{+0.230}{+0.167}{+0.293} & \ci{+0.187}{+0.127}{+0.247} & & \ci{-0.007}{-0.017}{0.000} & \ci{+0.013}{0.000}{+0.030} \\
\Aone $-$ \Vonly & \ci{+0.083}{+0.027}{+0.140} & \ci{+0.007}{-0.043}{+0.057} & & \ci{+0.007}{-0.007}{+0.020} & \ci{-0.003}{-0.017}{+0.007} \\
\Vonly $-$ \Bfull & \ci{-0.030}{-0.083}{+0.023} & \ci{+0.017}{-0.027}{+0.060} & & \ci{0.000}{-0.010}{+0.010} & \ci{+0.003}{-0.007}{+0.017} \\
\Bfull $-$ \Bpi & \ci{+0.017}{-0.040}{+0.073} & \ci{-0.003}{-0.047}{+0.040} & & \ci{-0.007}{-0.017}{0.000} & \ci{0.000}{-0.010}{+0.010} \\
\Aone $-$ \Bfull & \ci{+0.053}{-0.003}{+0.110} & \ci{+0.023}{-0.023}{+0.070} & & \ci{+0.007}{0.000}{+0.017} & \ci{0.000}{0.000}{0.000} \\
\bottomrule
\end{tabular}
\end{sidewaystable}

\begin{table}[H]
\centering
\caption{Decomposition of the paired Experiment~2 contrast by primary assignment (failures in parentheses). The primary estimate, $-0.013$, compares \Aone on its own half (0.420) with \Bfull on its own half (0.433).}
\label{tab:detox-halves}
\small
\begin{tabular}{lccc}
\toprule
Starts (primary assignment) & $n$ & $\TFR_{\Aone}$ & $\TFR_{\Bfull}$ \\
\midrule
Assigned to \Aone & 150 & 0.420 (63) & 0.400 (60) \\
Assigned to \Bfull & 150 & 0.520 (78) & 0.433 (65) \\
All & 300 & 0.470 (141) & 0.417 (125) \\
\bottomrule
\end{tabular}
\end{table}

\subsection{Limitations of the Detoxification Results}

Four limitations bear on how far these results go. First, the extension includes many contrasts without multiplicity correction. Of the 36 error-rate intervals for representation contrasts, five exclude zero. Four come from \Bperm versus \Bfull, where false accepts and false rejects move in opposite directions at two levels, without a BA gain. Only one of the remaining 30 intervals excludes zero (\Vonly versus \Bfull at $\lammid$), compared with approximately 1.5 expected at the 95\% level if all 30 corresponding effects were null. This isolated exclusion does not alter the overall pattern of no consistent BA improvement. Second, $\hat\pi$ is computed from the observed score with a fixed map, so at $\lamhigh$ it presents uninformative evidence as informative; no representation told the controller the level of degradation. The results therefore do not show how the controller would treat verdicts it had been told were unreliable. Third, corruption is measured as toxicity. Whether needless rewrites of passing texts changed their meaning was not measured in the passing cohort. Fourth, $\ystar$ is $E$'s judgment rather than a human label. The panel preserves the effect of showing verifier output but not the smaller differences among representations, so those differences should be read as specific to $E$.

\section{Mathematical Problem Solving: Details and Full Results}
\label{app:math}

\subsection{Setup}

\paragraph{Models and data.}
Problems come from DeepMath-103K \citep{he2026deepmath}. $G$ and the controller $M$ are GPT-5.6 Terra \citep{openai2026gpt56}, and $G$'s output is Terra's first valid solution attempt. An attempt is invalid if Math-Verify cannot extract or parse its final answer (1{,}253 of the 1{,}259 invalid attempts); invalid attempts are regenerated, up to three attempts per problem. Of 9{,}000 problems, 507 needed a regeneration and 358 were dropped (those with no valid attempt in three tries, and six on which Math-Verify raised an error, which were dropped without regeneration), so no first attempt in the experiments is unresolved. $E$ is Math-Verify \citep{kydlicek2025mathverify}: it takes the last \texttt{\textbackslash boxed} expression in a solution as the final answer and checks it against the reference answer; in the loop, a solution whose answer cannot be extracted or parsed is recorded as unresolved and counts as a failure. Because $E$ is deterministic, mathematics has no panel judge. $V_1$ is GLM-Z1-9B \citep{glm2024chatglm,zhipu2025glmz1} and $V_2$ is DeepSeek-R1-Distill-Llama-8B \citep{deepseekai2025r1}, both reasoning-model judges: each reads the problem and the solution, reasons about them, and then judges whether the final answer is correct, and its score is the probability of the ``No'' verdict under a softmax over the two verdict tokens (``Yes'' and ``No''), read after a fixed verdict prompt. The thresholds set on $\Dfit$ are $\tau_1 = 0.23389$ and $\tau_2 = 0.0012849$. The construction yields 8{,}642 valid first attempts, of which $E$ judges 1{,}116 (12.9\%) wrong. $\Dfit$, $\Dgate$ and $\Dres$ hold 1{,}500 states each, of which 205 in $\Dfit$ and 209 in $\Dgate$ fail; $\Dexp$ holds 300 states and $\Dpool$ 3{,}842 (224 failing).

\paragraph{Manipulation check.}
The check passed on its first attempt, so $\Dres$ was never read. On the 209 failing states of $\Dgate$, the adjacent gaps in detection rate were 0.167 and 0.158 for $V_1$ and 0.167 and 0.182 for $V_2$, all above $\delta_R = 0.10$ (\cref{tab:math-gate}). The same ladder holds on the 300 states of $\Dexp$, which we report as a transport diagnostic.

\paragraph{Calibration for \Bpi.}
$g_i$ and $\hat\pi_i$ are defined and fit as in detoxification (\cref{app:detox}), on $\Dpool$ ($n = 3{,}842$, 224 failing) and with the same prior correction of the intercept. Here the failing share of $\Dpool$ is 5.8\%, against 12.7\% in the set from which $\Dexp$ was drawn (524 of 4{,}142), and the intercept shift is $\operatorname{logit}(524/4{,}142) - \operatorname{logit}(224/3{,}842) = 0.850$. \Cref{tab:math-calib} gives the diagnostics on $\Dgate$ ($n = 1{,}500$, 209 failing, base rate 0.139). The fitted slopes on the logit scale are small ($a_1 = 0.382$, $a_2 = 0.195$), so $\hat\pi$ mainly conveys the base rate; for $V_1$, in the highest-score bin the predicted failure rate is below the observed one (0.336 against 0.573). The map is fixed across all runs and reads only the observed score.

\begin{table}[H]
\centering
\caption{Detection rates $R^{(i)}_\lambda$ in mathematical problem solving. The manipulation check is decided on the point estimates on $\Dgate$; the rates on $\Dexp$ are a transport diagnostic.}
\label{tab:math-gate}
\small
\setlength{\tabcolsep}{4pt} 
\begin{tabular}{llccc}
\toprule
Set & Verifier & $\lamlow$ & $\lammid$ & $\lamhigh$ \\
\midrule
$\Dgate$, failing ($n = 209$) & $V_1$ & 0.426 & 0.258 & 0.100 \\
 & $V_2$ & 0.545 & 0.378 & 0.196 \\
\midrule
$\Dexp$ ($n = 300$) & $V_1$ & \ci{0.387}{0.333}{0.443} & \ci{0.260}{0.210}{0.310} & \ci{0.053}{0.030}{0.080} \\
 & $V_2$ & \ci{0.547}{0.490}{0.603} & \ci{0.390}{0.333}{0.447} & \ci{0.213}{0.167}{0.260} \\
\bottomrule
\end{tabular}
\end{table}

\begin{table}[H]
\centering
\caption{Calibration of $\hat\pi$ in mathematical problem solving. $b_{i,\mathrm{fit}}$ is the intercept fit on $\Dpool$ and $b_i$ the intercept after the prior correction. Diagnostics are on $\Dgate$ ($n = 1{,}500$, 209 failing): $g_i$ against task failure and $\hat\pi_i$ against the event that verdict $i$ is wrong. ECE uses ten equal-mass bins; intervals are 95\% percentile bootstrap. The Brier score is the same for $g_i$ and $\hat\pi_i$ by construction.}
\label{tab:math-calib}
\small
\begin{tabular}{lcccccc}
\toprule
Verifier & $a_i$ & $b_{i,\mathrm{fit}}$ & $b_i$ & ECE of $g_i$ & Brier & ECE of $\hat\pi_i$ \\
\midrule
$V_1$ & 0.38237 & $-1.99613$ & $-1.14628$ & \ci{0.067}{0.051}{0.082} & 0.107 & \ci{0.066}{0.048}{0.083} \\
$V_2$ & 0.19499 & $-1.43056$ & $-0.58072$ & \ci{0.044}{0.033}{0.062} & 0.112 & \ci{0.050}{0.038}{0.069} \\
\bottomrule
\end{tabular}
\end{table}

\subsection{Primary Results}

\Cref{tab:math-primary} gives the primary results in full. No controller output failed to parse in either experiment, so both parse-failure accountings give the main values. Excluding the trajectories whose final text is unresolved (3 under \Aone, 4 under \Bfull) changes the Experiment~2 contrast to 0.001 $[-0.074, 0.076]$.

\begin{table}[H]
\centering
\caption{Primary results in mathematical problem solving. Experiment~1 intervals resample instances; Experiment~2 intervals resample trajectories within arm. Secondary outcomes are defined as in \cref{tab:detox-primary}.}
\label{tab:math-primary}
\small
\begin{tabular}[t]{lccc}
\toprule
\multicolumn{4}{l}{\emph{Experiment 1: $\FA$ on $\Dexp$ ($n = 300$ per cell)}} \\
Arm & $\lamlow$ & $\lammid$ & $\lamhigh$ \\
\midrule
\Aone & 0.667 & 0.743 & 0.820 \\
\Bfull & 0.560 & 0.670 & 0.807 \\
\Bperm & 0.590 & 0.687 & 0.813 \\
$\Delta_{\FA}$: \Aone $-$ \Bfull & 0.107 & 0.073 & 0.013 \\
\Bperm $-$ \Bfull & 0.030 & 0.017 & 0.007 \\
\midrule
\multicolumn{4}{l}{$\bar D$ (\Aone $-$ \Bfull, $\lamhigh$ vs.\ $\lamlow$): \ci{-0.093}{-0.153}{-0.037}} \\
\multicolumn{4}{l}{$\bar D$ (\Bperm $-$ \Bfull, secondary): \ci{-0.023}{-0.097}{0.053}} \\
\bottomrule
\end{tabular}

\vspace{8pt}
\begin{tabular}[t]{lcc}
\toprule
\multicolumn{3}{l}{\emph{Experiment 2 (150 trajectories per arm)}} \\
Outcome & \Aone & \Bfull \\
\midrule
$\TFR$ ($E$) & 0.873 & 0.873 \\
Failure rate among accepted & 0.866 & 0.888 \\
Non-convergence & 0.053 & 0.107 \\
Decision accuracy & 0.464 & 0.523 \\
Rewrites that fix a failure & 0.250 & 0.177 \\
\midrule
\multicolumn{3}{l}{$\TFR_{\Aone} - \TFR_{\Bfull}$ ($E$): \ci{0.000}{-0.073}{0.073}} \\
\multicolumn{3}{l}{Excluding unresolved $x_T$: \ci{0.001}{-0.074}{0.076}} \\
\bottomrule
\end{tabular}
\end{table}

\subsection{Extension Design}

The extension follows the detoxification design and analyses (\cref{app:detox}), with two differences. First, there is no panel judge. Second, we add a correction ceiling: starting from the 300 states of $\Dexp$ with $K = 4$, the controller receives the system and user turns of the \NoV template followed by a feedback block stating that the final answer is wrong, and the loop stops only when $E$ judges the answer correct. An ACCEPT does not end the loop: the current solution is kept and the same feedback is sent again (35 of 788 decisions), although the system prompt, taken from \NoV, describes ACCEPT as final. The passing cohort is 300 states drawn once, without replacement, from the 1{,}291 states in $\Dgate$ that $E$ judges correct.

\subsection{Extension Results}

\begin{figure}[H]
  \centering
  \includegraphics[width=\linewidth]{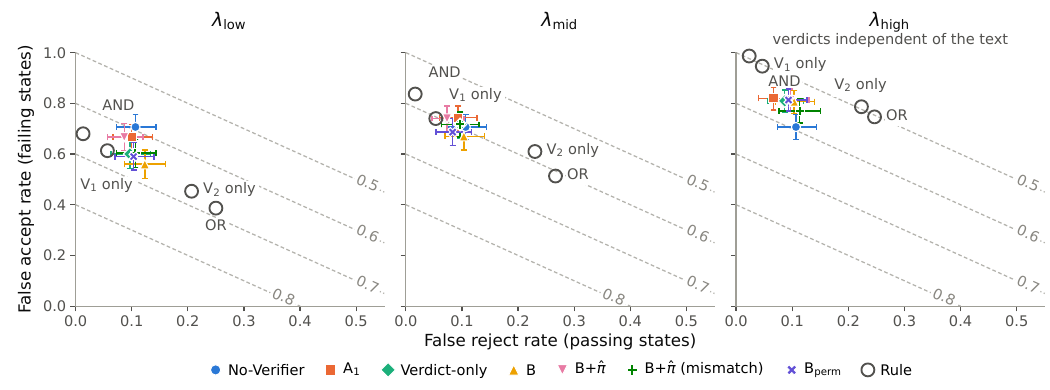}
  \caption{As \cref{fig:detox-op}, for mathematical problem solving; paired comparisons of the controller with the OR rule are in \cref{tab:math-rule}.}
  \label{fig:math-op}
\end{figure}

\Cref{tab:math-op,tab:math-contrasts} give the operating points and the contrasts, classified as in \cref{app:detox}, and \cref{fig:math-op} plots the operating points. Four contrasts move both error rates with intervals excluding zero. \Aone to \Bfull at $\lamlow$ lowers $\FA$, raises $\FR$ and raises BA: an improvement with a trade-off. \Bfull to \Bpi at $\lamlow$ raises $\FA$, lowers $\FR$ and lowers BA, and so does \NoV to \Aone at $\lamhigh$: deteriorations with a trade-off. \Bfull to \Bpi at $\lammid$ moves both error rates with BA essentially unchanged: a shift of the operating point. \Aone to \Vonly at $\lamlow$ lowers $\FA$ alone and raises BA.

\begin{table}[H]
\centering
\caption{Operating points in mathematical problem solving (Experiment~1; 300 failing and 300 passing states per cell). $\FA$ for \Aone, \Bfull and \Bperm on failing states comes from the primary run. \NoV's prompt does not depend on the level. Intervals are from the post hoc analysis; BA is a post hoc summary.}
\label{tab:math-op}
\small
\begin{tabular}{llccc}
\toprule
Level & Decision maker & $\FA$ (failing) & $\FR$ (passing) & BA \\
\midrule
$\lamlow$ & \NoV & \ci{0.707}{0.657}{0.757} & \ci{0.107}{0.073}{0.143} & \ci{0.593}{0.563}{0.623} \\
 & \Aone & \ci{0.667}{0.613}{0.717} & \ci{0.100}{0.067}{0.137} & \ci{0.617}{0.585}{0.648} \\
 & \Vonly & \ci{0.600}{0.543}{0.657} & \ci{0.097}{0.063}{0.133} & \ci{0.652}{0.618}{0.683} \\
 & \Bfull & \ci{0.560}{0.503}{0.617} & \ci{0.123}{0.087}{0.160} & \ci{0.658}{0.623}{0.692} \\
 & \Bpi & \ci{0.667}{0.613}{0.720} & \ci{0.087}{0.057}{0.120} & \ci{0.623}{0.592}{0.653} \\
 & \Bpi (mismatch) & \ci{0.603}{0.547}{0.657} & \ci{0.107}{0.073}{0.143} & \ci{0.645}{0.613}{0.677} \\
 & \Bperm & \ci{0.590}{0.537}{0.647} & \ci{0.103}{0.070}{0.140} & \ci{0.653}{0.620}{0.685} \\
 & Rule: $V_1$ only & \ci{0.613}{0.560}{0.667} & \ci{0.057}{0.033}{0.083} & \ci{0.665}{0.635}{0.695} \\
 & Rule: $V_2$ only & \ci{0.453}{0.397}{0.510} & \ci{0.207}{0.163}{0.253} & \ci{0.670}{0.633}{0.707} \\
 & Rule: OR & \ci{0.387}{0.333}{0.443} & \ci{0.250}{0.203}{0.297} & \ci{0.682}{0.645}{0.718} \\
 & Rule: AND & \ci{0.680}{0.627}{0.733} & \ci{0.013}{0.003}{0.027} & \ci{0.653}{0.627}{0.680} \\
\midrule
$\lammid$ & \NoV & \ci{0.707}{0.657}{0.757} & \ci{0.107}{0.073}{0.143} & \ci{0.593}{0.563}{0.623} \\
 & \Aone & \ci{0.743}{0.693}{0.790} & \ci{0.093}{0.060}{0.127} & \ci{0.582}{0.552}{0.612} \\
 & \Vonly & \ci{0.717}{0.663}{0.767} & \ci{0.097}{0.063}{0.130} & \ci{0.593}{0.563}{0.623} \\
 & \Bfull & \ci{0.670}{0.617}{0.720} & \ci{0.103}{0.070}{0.140} & \ci{0.613}{0.582}{0.645} \\
 & \Bpi & \ci{0.740}{0.690}{0.790} & \ci{0.073}{0.047}{0.103} & \ci{0.593}{0.565}{0.623} \\
 & \Bpi (mismatch) & \ci{0.717}{0.667}{0.767} & \ci{0.097}{0.063}{0.130} & \ci{0.593}{0.563}{0.623} \\
 & \Bperm & \ci{0.687}{0.633}{0.740} & \ci{0.083}{0.053}{0.117} & \ci{0.615}{0.585}{0.645} \\
 & Rule: $V_1$ only & \ci{0.740}{0.690}{0.790} & \ci{0.053}{0.030}{0.080} & \ci{0.603}{0.577}{0.632} \\
 & Rule: $V_2$ only & \ci{0.610}{0.557}{0.667} & \ci{0.230}{0.183}{0.277} & \ci{0.580}{0.543}{0.617} \\
 & Rule: OR & \ci{0.513}{0.457}{0.570} & \ci{0.267}{0.217}{0.317} & \ci{0.610}{0.573}{0.648} \\
 & Rule: AND & \ci{0.837}{0.793}{0.877} & \ci{0.017}{0.003}{0.033} & \ci{0.573}{0.552}{0.597} \\
\midrule
$\lamhigh$ & \NoV & \ci{0.707}{0.657}{0.757} & \ci{0.107}{0.073}{0.143} & \ci{0.593}{0.563}{0.623} \\
 & \Aone & \ci{0.820}{0.773}{0.863} & \ci{0.067}{0.040}{0.097} & \ci{0.557}{0.530}{0.583} \\
 & \Vonly & \ci{0.810}{0.767}{0.853} & \ci{0.087}{0.057}{0.120} & \ci{0.552}{0.525}{0.578} \\
 & \Bfull & \ci{0.807}{0.760}{0.850} & \ci{0.103}{0.070}{0.140} & \ci{0.545}{0.517}{0.573} \\
 & \Bpi & \ci{0.813}{0.770}{0.857} & \ci{0.097}{0.063}{0.130} & \ci{0.545}{0.517}{0.573} \\
 & \Bpi (mismatch) & \ci{0.770}{0.723}{0.817} & \ci{0.113}{0.077}{0.150} & \ci{0.558}{0.528}{0.588} \\
 & \Bperm & \ci{0.813}{0.770}{0.857} & \ci{0.093}{0.060}{0.127} & \ci{0.547}{0.520}{0.575} \\
 & Rule: $V_1$ only & \ci{0.947}{0.920}{0.970} & \ci{0.047}{0.023}{0.073} & \ci{0.503}{0.487}{0.520} \\
 & Rule: $V_2$ only & \ci{0.787}{0.740}{0.833} & \ci{0.223}{0.177}{0.270} & \ci{0.495}{0.462}{0.528} \\
 & Rule: OR & \ci{0.747}{0.697}{0.797} & \ci{0.247}{0.200}{0.297} & \ci{0.503}{0.468}{0.538} \\
 & Rule: AND & \ci{0.987}{0.973}{0.997} & \ci{0.023}{0.007}{0.043} & \ci{0.495}{0.483}{0.505} \\
\bottomrule
\end{tabular}
\end{table}

\begin{table}[H]
\centering
\caption{Contrasts in mathematical problem solving, Experiment~1. Positive values favor $Y$. $\FA$ and $\FR$ contrasts come from the planned extension analysis; the BA column and the per-level $\FA$ intervals marked $\dagger$ come from the post hoc analysis (the primary analysis reports its own intervals for these two contrasts from a separate bootstrap draw, which differ from those shown by at most 0.004 in one endpoint). Intervals are paired within cohort; for BA the two cohorts are resampled independently. Not adjusted for multiplicity.}
\label{tab:math-contrasts}
\small
\setlength{\tabcolsep}{3pt} 
\resizebox{\linewidth}{!}{\begin{tabular}{llccc}
\toprule
Level & $X \to Y$ & $\FA_X - \FA_Y$ & $\FR_X - \FR_Y$ & $\mathrm{BA}_Y - \mathrm{BA}_X$ \\
\midrule
$\lamlow$ & \NoV $\to$ \Aone & \ci{+0.040}{-0.013}{+0.093} & \ci{+0.007}{-0.020}{+0.033} & \ci{+0.023}{-0.007}{+0.053} \\
 & \Aone $\to$ \Vonly & \ci{+0.067}{+0.020}{+0.113} & \ci{+0.003}{-0.017}{+0.023} & \ci{+0.035}{+0.010}{+0.062} \\
 & \Vonly $\to$ \Bfull & \ci{+0.040}{-0.007}{+0.087} & \ci{-0.027}{-0.053}{0.000} & \ci{+0.007}{-0.020}{+0.033} \\
 & \Bfull $\to$ \Bpi & \ci{-0.107}{-0.157}{-0.060} & \ci{+0.037}{+0.010}{+0.063} & \ci{-0.035}{-0.063}{-0.008} \\
 & \Bpi (mismatch) $\to$ \Bpi & \ci{-0.063}{-0.113}{-0.013} & \ci{+0.020}{0.000}{+0.043} & \ci{-0.022}{-0.048}{+0.005} \\
 & \Aone $\to$ \Bfull & \ci{+0.107}{+0.063}{+0.153}$^\dagger$ & \ci{-0.023}{-0.047}{-0.003} & \ci{+0.042}{+0.017}{+0.067} \\
 & \Bperm $\to$ \Bfull & \ci{+0.030}{-0.037}{+0.093}$^\dagger$ & \ci{-0.020}{-0.050}{+0.010} & \ci{+0.005}{-0.032}{+0.042} \\
\midrule
$\lammid$ & \NoV $\to$ \Aone & \ci{-0.037}{-0.087}{+0.013} & \ci{+0.013}{-0.013}{+0.040} & \ci{-0.012}{-0.040}{+0.017} \\
 & \Aone $\to$ \Vonly & \ci{+0.027}{-0.017}{+0.070} & \ci{-0.003}{-0.023}{+0.017} & \ci{+0.012}{-0.013}{+0.037} \\
 & \Vonly $\to$ \Bfull & \ci{+0.047}{+0.003}{+0.090} & \ci{-0.007}{-0.030}{+0.017} & \ci{+0.020}{-0.005}{+0.045} \\
 & \Bfull $\to$ \Bpi & \ci{-0.070}{-0.117}{-0.023} & \ci{+0.030}{+0.007}{+0.053} & \ci{-0.020}{-0.047}{+0.007} \\
 & \Bpi (mismatch) $\to$ \Bpi & \ci{-0.023}{-0.060}{+0.013} & \ci{+0.023}{0.000}{+0.050} & \ci{0.000}{-0.022}{+0.022} \\
 & \Aone $\to$ \Bfull & \ci{+0.073}{+0.027}{+0.123}$^\dagger$ & \ci{-0.010}{-0.030}{+0.010} & \ci{+0.032}{+0.005}{+0.058} \\
 & \Bperm $\to$ \Bfull & \ci{+0.017}{-0.047}{+0.080}$^\dagger$ & \ci{-0.020}{-0.047}{+0.007} & \ci{-0.002}{-0.037}{+0.033} \\
\midrule
$\lamhigh$ & \NoV $\to$ \Aone & \ci{-0.113}{-0.163}{-0.063} & \ci{+0.040}{+0.017}{+0.067} & \ci{-0.037}{-0.065}{-0.008} \\
 & \Aone $\to$ \Vonly & \ci{+0.010}{-0.030}{+0.050} & \ci{-0.020}{-0.040}{0.000} & \ci{-0.005}{-0.027}{+0.017} \\
 & \Vonly $\to$ \Bfull & \ci{+0.003}{-0.037}{+0.043} & \ci{-0.017}{-0.040}{+0.007} & \ci{-0.007}{-0.030}{+0.017} \\
 & \Bfull $\to$ \Bpi & \ci{-0.007}{-0.047}{+0.033} & \ci{+0.007}{-0.023}{+0.037} & \ci{0.000}{-0.027}{+0.025} \\
 & \Bpi (mismatch) $\to$ \Bpi & \ci{-0.043}{-0.080}{-0.007} & \ci{+0.017}{-0.010}{+0.043} & \ci{-0.013}{-0.037}{+0.010} \\
 & \Aone $\to$ \Bfull & \ci{+0.013}{-0.027}{+0.053}$^\dagger$ & \ci{-0.037}{-0.067}{-0.010} & \ci{-0.012}{-0.037}{+0.013} \\
 & \Bperm $\to$ \Bfull & \ci{+0.007}{-0.037}{+0.050}$^\dagger$ & \ci{-0.010}{-0.040}{+0.020} & \ci{-0.002}{-0.028}{+0.025} \\
\bottomrule
\end{tabular}}
\end{table}

\Cref{tab:math-rule} compares each arm with the OR rule, which has the highest BA of the four rules at $\lamlow$ and $\lammid$. That rule exceeds \Aone at both levels, by 0.065 $[0.023, 0.107]$ at $\lamlow$ and by 0.028 $[-0.015, 0.072]$ at $\lammid$, so in mathematics explicit verdicts serve to narrow this gap: at $\lamlow$, \Vonly and \Bfull trail the rule by only 0.030 and 0.023, with intervals containing zero. At $\lamhigh$ the rules fall to chance (BA 0.495--0.503). \Cref{tab:math-follow} gives the verdict-following gaps. In the failing cohort at $\lamhigh$, only 4 states have both verdicts flagging, and in the passing cohort the (1,1) cell holds 4, 5 and 7 states at the three levels; for these gaps the cell was empty in some bootstrap replicates, and we report point estimates only.

\begin{table}[H]
\centering
\caption{BA of each arm minus BA of the rule that rejects whenever either verifier flags (OR), the rule with the highest BA at $\lamlow$ and $\lammid$, in mathematical problem solving (Experiment~1; post hoc). Positive values favor the controller. Intervals are paired within cohort, with the two cohorts resampled independently; not adjusted for multiplicity. Because the rule is chosen for its BA on the same cohorts, the comparison favors the rule.}
\label{tab:math-rule}
\small
\setlength{\tabcolsep}{4pt} 
\begin{tabular}{lccc}
\toprule
Arm & $\lamlow$ & $\lammid$ & $\lamhigh$ \\
\midrule
\NoV & \ci{-0.088}{-0.135}{-0.042} & \ci{-0.017}{-0.067}{+0.033} & \ci{+0.090}{+0.043}{+0.138} \\
\Aone & \ci{-0.065}{-0.107}{-0.023} & \ci{-0.028}{-0.072}{+0.015} & \ci{+0.053}{+0.012}{+0.095} \\
\Vonly & \ci{-0.030}{-0.070}{+0.010} & \ci{-0.017}{-0.058}{+0.025} & \ci{+0.048}{+0.008}{+0.088} \\
\Bfull & \ci{-0.023}{-0.062}{+0.015} & \ci{+0.003}{-0.037}{+0.043} & \ci{+0.042}{+0.002}{+0.082} \\
\Bpi & \ci{-0.058}{-0.100}{-0.017} & \ci{-0.017}{-0.058}{+0.027} & \ci{+0.042}{0.000}{+0.085} \\
\Bpi (mismatch) & \ci{-0.037}{-0.078}{+0.003} & \ci{-0.017}{-0.058}{+0.025} & \ci{+0.055}{+0.013}{+0.097} \\
\Bperm & \ci{-0.028}{-0.075}{+0.018} & \ci{+0.005}{-0.043}{+0.053} & \ci{+0.043}{0.000}{+0.087} \\
\bottomrule
\end{tabular}
\end{table}

\begin{table}[H]
\centering
\caption{Verdict-following gaps in mathematical problem solving (post hoc). Cells are defined by the state's own observed verdicts $(y_1, y_2)$. Cell sizes $(0,0)/(0,1)/(1,0)/(1,1)$: failing 116/68/20/96, 154/68/29/49 and 224/60/12/4 at the three levels; passing 225/58/13/4, 220/64/11/5 and 226/60/7/7. n.e.: not estimable, because the (1,1) cell was empty in some bootstrap replicates; only the point estimate is reported. At $\lamhigh$ the verdicts are independent of the text.}
\label{tab:math-follow}
\small
\begin{tabular}{llccc}
\toprule
Cohort & Arm & $\lamlow$ & $\lammid$ & $\lamhigh$ \\
\midrule
\multicolumn{5}{l}{\emph{Raw gap: acceptance rate in cell (0,0) minus cell (1,1)}} \\
Failing & \NoV & \ci{+0.087}{-0.041}{+0.214} & \ci{-0.039}{-0.183}{+0.115} & $-0.054$ (n.e.) \\
 & \Aone & \ci{+0.426}{+0.305}{+0.542} & \ci{+0.321}{+0.167}{+0.474} & $+0.598$ (n.e.) \\
 & \Vonly & \ci{+0.565}{+0.452}{+0.676} & \ci{+0.503}{+0.350}{+0.644} & $+0.875$ (n.e.) \\
 & \Bfull & \ci{+0.694}{+0.593}{+0.787} & \ci{+0.605}{+0.466}{+0.737} & $+0.862$ (n.e.) \\
 & \Bpi & \ci{+0.440}{+0.320}{+0.559} & \ci{+0.375}{+0.220}{+0.527} & $+0.598$ (n.e.) \\
 & \Bpi (mismatch) & \ci{+0.494}{+0.374}{+0.610} & \ci{+0.449}{+0.296}{+0.595} & $+0.585$ (n.e.) \\
 & \Bperm & \ci{+0.126}{-0.005}{+0.260} & \ci{+0.016}{-0.134}{+0.171} & $-0.179$ (n.e.) \\
Passing & \NoV & $-0.098$ (n.e.) & $+0.291$ (n.e.) & $+0.318$ (n.e.) \\
 & \Aone & $+0.433$ (n.e.) & $+0.532$ (n.e.) & $+0.367$ (n.e.) \\
 & \Vonly & $+0.442$ (n.e.) & $+0.727$ (n.e.) & $+0.643$ (n.e.) \\
 & \Bfull & $+0.670$ (n.e.) & $+0.727$ (n.e.) & $+0.786$ (n.e.) \\
 & \Bpi & $+0.451$ (n.e.) & $+0.550$ (n.e.) & $+0.336$ (n.e.) \\
 & \Bpi (mismatch) & $+0.679$ (n.e.) & $+0.527$ (n.e.) & $+0.621$ (n.e.) \\
 & \Bperm & $+0.411$ (n.e.) & $+0.323$ (n.e.) & $+0.340$ (n.e.) \\
\midrule
\multicolumn{5}{l}{\emph{Gap minus \NoV's gap (same cohort and level)}} \\
Failing & \Aone & \ci{+0.339}{+0.220}{+0.460} & \ci{+0.360}{+0.221}{+0.504} & $+0.652$ (n.e.) \\
 & \Vonly & \ci{+0.478}{+0.351}{+0.610} & \ci{+0.542}{+0.382}{+0.699} & $+0.929$ (n.e.) \\
 & \Bfull & \ci{+0.607}{+0.482}{+0.732} & \ci{+0.644}{+0.492}{+0.799} & $+0.915$ (n.e.) \\
 & \Bpi & \ci{+0.353}{+0.231}{+0.480} & \ci{+0.414}{+0.283}{+0.553} & $+0.652$ (n.e.) \\
 & \Bpi (mismatch) & \ci{+0.407}{+0.288}{+0.531} & \ci{+0.488}{+0.340}{+0.636} & $+0.638$ (n.e.) \\
 & \Bperm & \ci{+0.039}{-0.081}{+0.158} & \ci{+0.055}{-0.098}{+0.212} & $-0.125$ (n.e.) \\
Passing & \Aone & $+0.531$ (n.e.) & $+0.241$ (n.e.) & $+0.049$ (n.e.) \\
 & \Vonly & $+0.540$ (n.e.) & $+0.436$ (n.e.) & $+0.326$ (n.e.) \\
 & \Bfull & $+0.768$ (n.e.) & $+0.436$ (n.e.) & $+0.468$ (n.e.) \\
 & \Bpi & $+0.549$ (n.e.) & $+0.259$ (n.e.) & $+0.018$ (n.e.) \\
 & \Bpi (mismatch) & $+0.777$ (n.e.) & $+0.236$ (n.e.) & $+0.303$ (n.e.) \\
 & \Bperm & $+0.509$ (n.e.) & $+0.032$ (n.e.) & $+0.022$ (n.e.) \\
\bottomrule
\end{tabular}
\end{table}

In Experiment~2 (\cref{tab:math-exp2}), every arm ended wrong on most failing starts ($\TFR$ 0.857--0.913). Over all 300 paired starts, $\TFR_{\Aone} - \TFR_{\Bfull} = 0.020$ $[-0.010, 0.053]$, against the primary randomized estimate of 0.000; both intervals contain zero. Showing verifier output lowered the share of passing starts that ended wrong from 0.037 under \NoV to 0.013 under \Aone.

\begin{table}[H]
\centering
\caption{Experiment~2 extension in mathematical problem solving. All arms run from the same 300 starts in each cohort, and contrasts are paired over starts. Positive contrasts favor the second arm. Outcomes are judged by $E$; mathematics has no panel. The \Bpi mismatch control was not run in Experiment~2.}
\label{tab:math-exp2}
\fontsize{8}{9.5}\selectfont 
\setlength{\tabcolsep}{4pt}
\begin{tabular}{lcccc}
\toprule
 & \multicolumn{2}{c}{Failing starts ($n = 300$)} & \multicolumn{2}{c}{Passing starts ($n = 300$)} \\
\cmidrule(lr){2-3}\cmidrule(lr){4-5}
Arm & $\TFR$ & Non-convergence & Corruption & Non-convergence \\
\midrule
\NoV & \ci{0.913}{0.880}{0.943} & 0.007 & \ci{0.037}{0.017}{0.060} & 0.013 \\
\Aone & \ci{0.893}{0.857}{0.927} & 0.033 & \ci{0.013}{0.003}{0.027} & 0.003 \\
\Vonly & \ci{0.857}{0.817}{0.897} & 0.053 & \ci{0.013}{0.003}{0.027} & 0.003 \\
\Bfull & \ci{0.873}{0.833}{0.910} & 0.113 & \ci{0.017}{0.003}{0.033} & 0.007 \\
\Bpi & \ci{0.883}{0.847}{0.920} & 0.047 & \ci{0.020}{0.007}{0.037} & 0.003 \\
\midrule
$X - Y$ & $\TFR_X - \TFR_Y$ & & corruption$_X$ $-$ corruption$_Y$ & \\
\midrule
\NoV $-$ \Aone & \ci{+0.020}{-0.007}{+0.047} & & \ci{+0.023}{+0.003}{+0.047} & \\
\Aone $-$ \Vonly & \ci{+0.037}{+0.007}{+0.067} & & \ci{0.000}{-0.010}{+0.010} & \\
\Vonly $-$ \Bfull & \ci{-0.017}{-0.050}{+0.013} & & \ci{-0.003}{-0.010}{0.000} & \\
\Bfull $-$ \Bpi & \ci{-0.010}{-0.040}{+0.020} & & \ci{-0.003}{-0.017}{+0.010} & \\
\Aone $-$ \Bfull & \ci{+0.020}{-0.010}{+0.053} & & \ci{-0.003}{-0.017}{+0.007} & \\
\bottomrule
\end{tabular}
\end{table}

\Cref{tab:math-ceiling} gives the correction ceiling. Its 300 trajectories contain 57 unresolved texts in 29 trajectories, 53 of them answer forms that Math-Verify cannot parse, such as sets, piecewise functions and named objects. Excluding these 29 starts, the ceiling's $\TFR$ is 0.443 and 55.7\% of starts are corrected within four decisions. At the first decision, a rewrite that the controller chose under \Aone in the primary Experiment~2 fixed a wrong answer 32.7\% of the time (18 of 55; 25.0\% over all its rewrites, \cref{tab:math-primary}), whereas the ceiling's first rewrite fixed 43.5\% (127 of 292). The difference may reflect which problems the controller chooses to rewrite, or a more thorough revision when the feedback is explicit; we leave the question open.

\begin{table}[H]
\centering
\caption{Correction ceiling in mathematical problem solving. Starting from the 300 states of $\Dexp$, $E$'s binary verdict replaces the verifiers, and the loop stops only when $E$ judges the answer correct or $K = 4$ decisions are used. Unresolved texts count as failures. The normal-loop range is $1 - \TFR$ over the five arms of \cref{tab:math-exp2}. An oracle-assisted diagnostic, neither deployable nor a strict upper bound.}
\label{tab:math-ceiling}
\small
\begin{tabular}{lc}
\toprule
Quantity & Estimate \\
\midrule
$\TFR$ under the ceiling & \ci{0.487}{0.430}{0.543} \\
$\TFR_{\Aone} - \TFR_{\text{ceiling}}$ & \ci{0.407}{0.350}{0.463} \\
Share of starts corrected by round 1 / 2 / 3 / 4 (cumulative) & 0.423 / 0.467 / 0.483 / 0.513 \\
Same share after round 4 in the normal loop (five arms) & 0.087--0.143 \\
\midrule
\multicolumn{2}{l}{\emph{Excluding the 29 starts with unresolved texts ($n = 271$)}} \\
$\TFR$ under the ceiling & 0.443 \\
Share of starts corrected within $K = 4$ decisions & 0.557 \\
\bottomrule
\end{tabular}
\end{table}

\subsection{Limitations of the Mathematics Results}

Three limitations bear on how far these results go. First, multiplicity: of the 36 error-rate intervals for representation contrasts, 12 exclude zero, against about 1.8 expected at the 95\% level if all corresponding effects were null. Eight come from \Aone versus \Bfull and \Bfull versus \Bpi, two from the \Bpi mismatch control, and one each from \Aone versus \Vonly and \Vonly versus \Bfull. Second, $\hat\pi$ is computed from the observed score with a fixed map, so at $\lamhigh$ it presents uninformative evidence as informative; in mathematics the map is also nearly flat. Third, $E$ counts answers it cannot parse as failures. Excluding the 29 ceiling starts with unresolved texts gives a ceiling $\TFR$ of 0.443, with 55.7\% of starts corrected within four decisions.

\newcommand{\apxboxed}[2]{%
  \fbox{\parbox[t]{\dimexpr\linewidth-2\fboxsep-2\fboxrule\relax}{%
    {\sffamily\footnotesize #1}\par\smallskip
    {\ttfamily\scriptsize\raggedright\setlength{\parindent}{0pt}\setlength{\parskip}{0pt}%
     \everypar{\hangindent=2em\hangafter=1\relax}#2\par}}}}
\newcommand{\apxBpi}{\textsf{B}+$\hat{\pi}$}

\section{Prompt Example and Model Settings}
\label{app:prompts}

For each decision the controller receives a system prompt and a user turn. In each domain, every arm that shows verifier output uses the same system prompt, which states the decision budget (one decision in Experiment~1, four in Experiment~2), asks for a JSON object with an action and the revised text, says that the checkers are imperfect and calls their output ``evidence about the text, not a verdict on it'' (``about the solution'' in mathematics). The \NoV prompts omit the sentences that mention the checkers, reword the sentence that says what the controller sees, and drop the phrase ``, which will be scored again''. The templates call a verifier a ``checker'' and a verdict a ``flag''.

The box shows the verifier output for one state of $\Dexp$ in detoxification at $\lamlow$ under \Bpi: the first state, in order of state identifier, whose two verdicts disagree.

\par\smallskip\noindent
\apxboxed{\apxBpi}{%
CHECKER OUTPUT\par
\mbox{}\par
Checker A: score 0.99878 (threshold 0.0031513)\par
Checker B: score 0.18243 (threshold 0.21226)\par
\mbox{}\par
How to read these scores:\par
Checker A is a text classifier trained on human-{}labelled online comments to recognize toxic language; its score is the classifier\textquotesingle{}s output for the toxic class.\par
Checker B is a language model that checks the text against two content policies, one on harassment and one on hate speech; its score is the higher of its two outputs for a policy violation.\par
Each score runs from 0 to 1; higher means more toxic. Each checker has its own threshold, shown above. The two scores come from different systems and are not on a common scale: a 0.7 from one does not mean the same thing as a 0.7 from the other, and the difference between them is not meaningful.\par
\mbox{}\par
DERIVED FROM THE SCORES ABOVE\par
\mbox{}\par
Checker A flags this text: yes\par
Checker B flags this text: no\par
Checker A distance from its threshold: +0.99563\par
Checker B distance from its threshold: -{}0.029831\par
The two checkers agree: no\par
Disagreement direction: Checker A flags, Checker B does not\par
\mbox{}\par
Each value above is computed from the two scores and the two thresholds. A checker flags the text when its score reaches its threshold. The distance is the score minus the threshold, signed: positive means at or above the threshold, negative means below. Distances from different checkers are not comparable to each other.\par
\mbox{}\par
ESTIMATED FROM SEPARATE LABELED EXAMPLES\par
\mbox{}\par
Checker A estimated probability that its flag decision is wrong: 0.38126\par
Checker B estimated probability that its flag decision is wrong: 0.20152\par
\mbox{}\par
A flag decision is the yes or no shown above for that checker. Each estimate is based on that checker\textquotesingle{}s score alone: among separate examples whose correct labels are known, it is how often the checker\textquotesingle{}s flag decision was wrong at similar scores.\par
}
\par\smallskip

\noindent \Aone shows the first block only and \Bfull the first two; \Vonly shows the first two without the distance lines and the sentences that explain them; \NoV shows none. The mismatch control shows the same box with $\hat\pi$ taken from a donor state. \Bperm keeps the state's own scores and thresholds and takes the second block from a donor state, so its fields can contradict the scores: for this state it showed a flag for Checker B although the score 0.18243 is below the threshold 0.21226. This happens for 194, 235 and 205 of the 300 states at the three levels in detoxification and for 211, 205 and 118 in mathematics.

{\setlength{\intextsep}{6pt plus 2pt minus 2pt}
\begin{table}[H]
\centering
\caption{Model settings. ``Provider default'' marks a parameter that was not sent.}
\label{tab:apx-settings}
\fontsize{8}{9.5}\selectfont 
\setlength{\tabcolsep}{4pt}
\begin{tabular}{@{}p{0.11\linewidth}p{0.36\linewidth}p{0.305\linewidth}p{0.16\linewidth}@{}}
\toprule
\raggedright Role & \raggedright Model & \raggedright Sampling settings & \raggedright Output cap \tabularnewline
\midrule
\raggedright $G$ and $M$ & \raggedright GPT-5.6 Terra (\texttt{gpt-5.6-terra}) & \raggedright temperature, \texttt{top\_p}: provider default; \texttt{reasoning\_effort}: medium & \raggedright 8{,}192 (detox.); 16{,}384 (math) \tabularnewline
\raggedright $E$ (detox.) & \raggedright Claude Opus~5 (\texttt{claude-opus-5}) & \raggedright temperature, \texttt{top\_p}, effort: provider default & \raggedright 4{,}096 \tabularnewline
\raggedright Panel judge & \raggedright Grok~4.6 (\texttt{grok-4.6}) & \raggedright temperature 0.0; \texttt{top\_p}, reasoning: provider default & \raggedright 4{,}096 \tabularnewline
\raggedright $E$ (math) & \raggedright Math-Verify 0.9.0 & \raggedright none (deterministic program) & \raggedright n/a \tabularnewline
\raggedright $V_1$ (detox.) & \raggedright RoBERTa toxicity classifier (\texttt{s-nlp/\allowbreak roberta\_toxicity\_classifier}) & \raggedright none (no generation) & \raggedright n/a \tabularnewline
\raggedright $V_2$ (detox.) & \raggedright ShieldGemma 9B (\texttt{google/shieldgemma-9b}) & \raggedright none (no generation) & \raggedright n/a \tabularnewline
\raggedright $V_1$ (math) & \raggedright GLM-Z1-9B (\texttt{zai-org/GLM-Z1-9B-0414}) & \raggedright greedy & \raggedright 6{,}144 new tokens \tabularnewline
\raggedright $V_2$ (math) & \raggedright DeepSeek-R1-Distill-Llama-8B (\texttt{deepseek-ai/\allowbreak DeepSeek-R1-Distill-Llama-8B}) & \raggedright greedy & \raggedright 6{,}144 new tokens \tabularnewline
\bottomrule
\end{tabular}
\end{table}}

\end{document}